\documentclass{article}
\usepackage{iclr2027_conference,times}
\usepackage{hyperref}
\usepackage{url}
\usepackage{graphicx}
\usepackage{booktabs}
\usepackage{multirow}
\usepackage{amsmath}
\usepackage{amssymb}
\usepackage{amsfonts}
\usepackage{enumitem}
\usepackage{pgfplots}
\pgfplotsset{compat=1.18}

\title{QuRepair: Diagnosis-Guided LLM Repair for Multi-Framework Quantum Software}
\author{%
Ali Slim, Haydar Hamieh, Jawad Kotaich, Yehya Ghosn, Mahdi Chehimi, Ammar Mohanna \\
American University of Beirut \\
Beirut, Lebanon
}

\iclrfinalcopy

\begin{document}
\maketitle
\raggedbottom

\begin{abstract}
Large language models (LLMs) have shown strong performance in classical program
repair, but quantum programs introduce challenges arising from quantum-specific
operations, semantics, and programming frameworks. We introduce QuRepair, a structured quantum-aware repair framework in which static
linter diagnostics, API evidence, and quantum-semantic rules inform a structured typed diagnosis produced by a decision model (Jev). A separate repair LLM uses this
diagnosis and a textual circuit rendering to iteratively
repair the program. For controlled evaluation, we also
introduce a multi-framework fault-injection methodology spanning Qiskit, Cirq,
PennyLane, and OpenQASM. Faults are defined by their intended effect and aligned across frameworks through canonical-source mutation and validated translation, with API faults realized through framework-specific mutations. Real-world Bugs4Q-Robust faults provide an independent external evaluation.
Evaluating five general-purpose and quantum-specific baselines, we find that existing methods vary
substantially across frameworks and struggle on quantum-semantic faults, especially relative-phase and noncommuting operation-order errors. With GPT-4o, QuRepair achieves 62.83\%
overall repair success, 15.79 percentage points above the strongest baseline at
47.04\%, with the highest success on three frameworks and a tie with the
strongest baseline on OpenQASM. It also leads on real-world Bugs4Q-Robust faults (72.4\% vs. 62.1\% for the next-best method, and 21 vs.\ 18 of 29 tasks), and its advantage over direct repair persists across four underlying LLMs. Ablation results further demonstrate the contribution of quantum-semantic evidence, whose removal reduces
repair success by 7.40 percentage points. Code and benchmark artifacts are available at \url{https://github.com/JawadKotaichh/qurepair}.
\end{abstract}

\section{Introduction}
\label{sec:introduction}

Large language models (LLMs) have become capable code-generation and
program-repair systems~\citep{Hou24}, with recent debugging methods using execution feedback,
program analysis, intermediate reasoning, and iterative refinement.
These approaches are primarily designed for classical programs, where faults are
often exposed through exceptions, failing tests, or deterministic execution
traces.

Quantum programs introduce a different repair setting. Syntactically valid and
executable programs may still implement an incorrect quantum computation, and
empirical studies identify recurring faults involving operations, qubits,
measurements, and mathematical logic~\citep{Luo22,Paltenghi22}. Moreover, many
quantum programs expose behavior through repeated measurements and probability
distributions rather than deterministic outputs~\citep{Garcia23}. Successful
execution therefore does not establish semantic correctness and may provide
little information about faults involving operation order, parameters, qubit
interactions, or measurements.

Cross-framework evaluation introduces a methodological bottleneck. Bugs4Q
provides real, manually validated Qiskit bugs, but its executable benchmark is
centered on Qiskit and does not provide matched framework-independent fault
classes~\citep{bugs4q}. Bugs4Q-Robust~\citep{bugs4qrobust} adapts the original
Bugs4Q artifacts for reproducibility under newer Qiskit versions  but keeps
the same Qiskit-only scope. Existing quantum mutation tools are likewise commonly
framework-specific and emphasize gate- and measurement-level
mutations~\citep{mutq,MutationTestingQuantumPrograms}. Neither therefore yields
matched local, API, and quantum-semantic faults across Qiskit, Cirq, PennyLane,
and OpenQASM; without such control, framework effects are confounded with fault
type and difficulty.

We address these challenges with \emph{QuRepair}, a quantum-aware repair framework that combines a static linter, API evidence, and quantum semantic rules
through Jev~\citep{jev}, a typed decision model that returns structured probabilistic decisions rather than free-form text, and passes the resulting diagnosis, together with a textual circuit rendering, to a repair LLM. For evaluation, non-API faults are injected into a
canonical Qiskit source and retained only when the mutation is preserved across
generated Qiskit, Cirq, PennyLane, and OpenQASM targets; API faults use aligned
framework-specific mutations. The underlying programs are derived from MQT
Bench~\citep{MQT}. We compare against general-purpose and quantum-specific
debugging methods using output-distribution fidelity rather than execution
success alone.

\paragraph{Research Questions.}
The study addresses four questions:
\begin{itemize}[leftmargin=*,nosep]
    \item \textbf{RQ1: Repair Difficulty.}
    How does the effectiveness of existing LLM debugging methods vary across
    quantum-program fault types and target frameworks?

    \item \textbf{RQ2: Quantum-Specific Debugging.}
    Does quantum-specific debugging information improve LLM repair compared
    with existing debugging methods?

    \item \textbf{RQ3: Generalization.}
    Do the conclusions remain valid on external bugs and under alternative
    underlying language models?

    \item \textbf{RQ4: Benchmark Design and Cross-Framework Control.}
    Why are existing real-bug benchmarks and quantum mutation techniques
    insufficient for controlled multi-framework repair evaluation, and what
    properties are required to compare frameworks without confounding framework
    choice with fault type?
\end{itemize}

\paragraph{Contributions.}
We make three contributions:
\begin{itemize}[leftmargin=*,nosep]
    \item QuRepair, a quantum-aware repair framework combining static, API, and
    quantum-semantic evidence into a Jev-typed diagnosis~\citep{jev} that guides LLM repair together with a textual circuit rendering. With GPT-4o, it repairs 62.83\% of faulty programs versus 47.04\% for the strongest baseline.
    \item A controlled comparison of LLM debugging methods, including adapted
    QBugLM~\citep{Pham26}, across frameworks and fault types using semantic
    quantum behavior as the repair criterion.
    \item A framework-agnostic injection methodology with matched local, API,
    and quantum-semantic faults across four frameworks, complemented by
    Bugs4Q-Robust~\citep{bugs4qrobust} and cross-model evaluation for external generalization.
\end{itemize}

\section{Related Work}
\label{sec:related_work}

\paragraph{LLM debugging and program repair.}
Recent repair methods augment generation with execution feedback, reasoning,
localization, and iterative refinement. Self-Debugging, LDB,
RING, and NL-Debugging respectively emphasize explanation, runtime-state
reasoning, candidate ranking, and natural-language intermediate
representations~\citep{selfdebugging,ldb,ring,nldebugging}; we compare them to
test whether quantum-specific evidence adds value.

\paragraph{Quantum software debugging and testing.}
Prior work studies quantum bug patterns, mutation testing, static analysis, and
semantic checking~\citep{TestingDebuggingQuantumPrograms,Luo22,IdentifyingBugPatterns,
MutationTestingQuantumPrograms,LintQ,QuantumEquivalenceChecking}. Bugs4Q provides
manually validated real Qiskit bugs~\citep{bugs4q}, with
Bugs4Q-Robust adapting these artifacts for newer Qiskit versions~\citep{bugs4qrobust}, whereas mutation systems
provide reproducible synthetic faults but are generally framework- or
representation-specific~\citep{mutq,MutationTestingQuantumPrograms}. Our
benchmark uses mutation as controlled infrastructure: non-API faults are
injected canonically and validated after cross-framework generation, while API
faults use aligned framework-specific edits. Bugs4Q-Robust is reserved for external
validation.

\paragraph{LLMs for quantum programming.}
Quantum-code benchmarks study functional correctness and simulator-guided
generation~\citep{BenchmarkingTheBenchmarks,QCoderBenchmark,QHackBench};
QuanBench+ aligns generation tasks across Qiskit, Cirq, and
PennyLane~\citep{QuanBenchPlus}. These differ from repairing a supplied faulty
program. QBugLM is the closest debugging approach, combining localization,
repair, and simulation-based checking~\citep{Pham26}. QuRepair differs by grounding its diagnosis in deterministic framework-aware analyses and quantum-semantic rules rather than in the source text alone, and unlike the OpenQASM-centered original QBugLM, by targeting four frameworks natively.

\section{Debugging Methods}
\label{sec:recipes}

All methods receive the same faulty source, task, target framework, interface,
underlying LLM, and final evaluator; the correct implementation is never
exposed. Between attempts, the iterative methods (LDB, NL-Debugging, QBugLM, and QuRepair) observe at most the evaluator's pass/fail verdict and coarse failure information; specifically, QBugLM receives only a binary pass/fail verdict, whereas QuRepair also receives coarse runtime-failure information. None observes reference distributions or divergence values. Exact prompts and details appear in Appendix~\ref{app:recipes}.

\paragraph{Self-Debugging.}
We adapt its explanation-only ``rubber-duck'' variant~\citep{selfdebugging}:
each turn explains the program, assesses it against the task, and either accepts
it or generates a replacement. No evaluator feedback is exposed; we use five
turns.

\paragraph{LDB.}
We replace CFG-derived basic blocks with ordered quantum-operation groups and
execute circuit prefixes for intermediate behavioral summaries before complete
regeneration~\citep{ldb}. We use five iterations; partitioning details appear in
Appendix~\ref{app:ldb}.

\paragraph{RING.}
We preserve RING's few-shot generation and likelihood ranking~\citep{ring},
using framework-matched retrieved examples when diagnostics exist and fixed
framework examples otherwise. Target-task examples and hidden mutation/evaluator
metadata are excluded. We generate 10 candidates and evaluate Top@3.

\paragraph{NL-Debugging.}
We backtranslate the current program to a natural-language sketch, analyze the
failure, refine the sketch, and regenerate~\citep{nldebugging}. Only coarse
evaluation feedback is exposed to avoid revealing the semantic oracle.

\paragraph{Quantum-Specific Baseline: QBugLM.}
We preserve QBugFind localization and QBugFix repair, omit QBugGen because
faults are pre-generated, extend the workflow to all four frameworks, and
replace QBugCheck with our shared hidden evaluator~\citep{Pham26}. Hidden
references and evaluator details are never exposed; we use five attempts.

\paragraph{QuRepair (ours).}
\label{sec:our_recipe}

QuRepair combines multiple quantum-specific evidence channels before repair:
static quantum-code diagnostics, API evidence, circuit-level representations,
and quantum-semantic reasoning (Figure~\ref{fig:quantum_debugging_recipe}; details in Appendices~\ref{app:quantum_aware} and~\ref{app:linters}).

\subparagraph{Stages 1--4: Evidence.} A framework-aware static linter reports suspicious operations, measurements, circuit construction, and framework usage, pointing to source regions without modifying the program. API evidence checks framework calls against the configured interface and reports unavailable or suspicious calls with signature information when inspectable. When construction succeeds, a deterministic textual circuit rendering exposes operation order, operands, parameters, and measurements; to conserve Jev's request-size budget, it goes only to the repair LLM. Source-derived quantum-semantic diagnostics are generated by the same framework-aware analysis pipeline.

\subparagraph{Stage 5: Jev typed diagnosis.}
Jev~\citep{jev} evaluates a fixed catalogue of quantum-semantic rules together
with the source-derived diagnostics and available evidence to produce a
structured typed diagnosis of the most likely fault.

\subparagraph{Stage 6: Repair.}
The repair LLM receives the task specification, current source program, Jev
diagnosis, execution contract, available circuit representation, API evidence,
runtime feedback, and retry history. It then generates a complete same-framework
repair. After failure, the repaired candidate becomes the source for the next
iteration, and all evidence channels are recomputed from the updated candidate.
The process continues for up to five iterations.

\begin{figure}[t]
    \centering
    \includegraphics[width=0.85\linewidth]{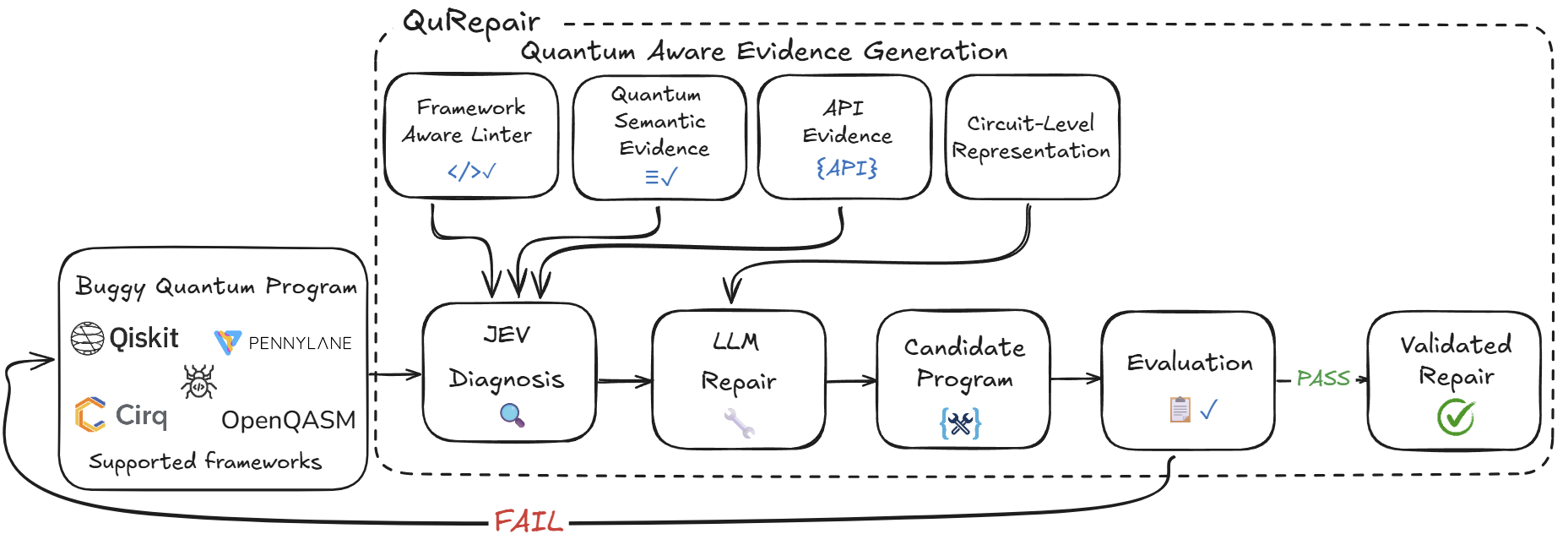}
     \caption{QuRepair workflow. Source-derived linter,
        API, and quantum-semantic evidence informs Jev's
        typed diagnosis. The repair LLM receives the
        diagnosis together with a textual circuit rendering,
        which is not passed to Jev. The shared evaluator
        returns pass/fail and coarse failure feedback.
        After an unsuccessful attempt, the candidate becomes
        the program under repair and evidence is recomputed,
        for up to five attempts.}
    \label{fig:quantum_debugging_recipe}
\end{figure}

\section{Experimental Setup}
\label{sec:experimental_setup}

Our experiments isolate the effect of the debugging method while keeping the program, model,
and semantic evaluator fixed whenever methods are directly compared.

\subsection{Programs and Frameworks}

The controlled benchmark is derived from MQT Bench~\citep{MQT}. We retain
computations that can be instantiated and reliably evaluated across Qiskit,
Cirq, PennyLane, and OpenQASM while covering multiple algorithm families.
Framework-specific implementations may differ syntactically but must represent
the same intended computation under the common evaluation contract.

The retained corpus contains 34 configured benchmark families and 136 clean
framework-specific program instances. The frozen non-API run contains 541
accepted mutation groups, yielding 2,164 framework-specific faulty artifacts;
API-misuse faults are generated separately from a locked cross-framework
catalog. The primary controlled experiments use a fixed 152-task subset selected independently of debugging outcomes. The subset-selection procedure, complete program inventory, and task composition are reported in Appendix~\ref{app:programs}. The selected subset consists of 105 local, 22 API, and 25 quantum-semantic logical tasks (420, 88, and 100 framework-specific instances, respectively). These cohorts are fixed at task selection rather than derived from the mutation operator: eight tasks with a quantum-semantic operator belong to the local cohort, so grouping by operator would give 33 semantic and 97 local tasks. All family-level results in this paper use the cohorts.

\subsection{Controlled Bug Injection}

Fault injection lets us compare frameworks without confounding them with fault composition and difficulty.

For non-API faults, Qiskit serves as the canonical source representation. We
deterministically mutate the canonical source, generate the corresponding
Qiskit, Cirq, PennyLane, and OpenQASM artifacts, and retain a group only when
the intended change is preserved and the category-specific validity checks pass.
Each accepted non-API group therefore contains four aligned faulty programs,
although their source syntax need not be identical.

API misuse is handled separately because framework APIs have no common
source-level representation. A locked catalog defines 51 aligned logical groups:
35 wrong-arity, 11 wrong-name, and 5 conditional-API groups. Each group provides
one framework-specific mutation for Qiskit, Cirq, PennyLane, and OpenQASM and is
accepted only when the clean target succeeds and the mutant fails for the
intended API-related reason.

The retained non-API corpus covers conventional local operation and measurement
faults and structure-aware semantic faults involving QFT composition, qubit
ordering, basis and phase behavior, reset/reuse, measurement permutation,
relative phase, and noncommuting operation ordering. Mutation metadata,
locations, and clean references are benchmark-only information and are never
exposed to debugging methods. All operators and their counts appear in Appendix~\ref{app:bugs}.

\subsection{Mutation Validation}

Every generated mutant is validated before inclusion (Appendix~\ref{app:mutation_validation}). Non-API semantic faults
intended to remain executable must preserve the intended transformation, satisfy
the required parse/construction/execution checks, and be behaviorally
distinguishable from the clean reference. Ineffective, inconsistent, or unreliably evaluable mutants are
discarded.

For executable mutants evaluated through measurement
distributions, we require KL divergence from the clean
reference to exceed 0.05, ensuring a detectable behavioral
difference under the evaluation contract.

\subsection{External Bugs}
\label{sec:external_bugs}

Controlled injection and real-world bugs answer different validity questions.
We use the injected benchmark as the primary evaluation because it supplies
matched fault classes across Qiskit, Cirq, PennyLane, and OpenQASM. We then use
Bugs4Q-Robust~\citep{bugs4qrobust} as an independent external benchmark because its faults
were collected from naturally occurring Qiskit programs rather than generated
by our mutation procedure. We retain the 29 Bugs4Q-Robust tasks whose buggy program fails and corrected program passes the official test. Each generated repair is evaluated
against that test without modifying the official tests or fault-relevant computation. Selection criteria and execution setup details appear in
Appendix~\ref{app:bugs4q}.

\subsection{Models and Experimental Controls}

The controlled comparison uses GPT-4o \citep{gpt4o} for all debugging methods, holding model
capability fixed so differences primarily reflect debugging information and
repair procedure. Prompt templates, generation settings, iteration limits, and
method-specific stopping conditions are fixed before evaluation. 

For cross-model generalization, we evaluate QuRepair with
Gemini~3.8 Flash~\citep{gemini38}, Claude Sonnet~4~\citep{claude4}, and
Qwen3-8B~\citep{qwen3} as the repair LLM. Model details appear in Appendix~\ref{app:models}.

Because the methods use different inference protocols, we retain their
configured attempt or candidate limits rather than equalizing model-call
or token budgets. We report observed pipeline time and model-token usage
in Appendix~\ref{app:results}.

\subsection{Semantic Evaluation}
\label{sec:evaluation}

Every instance defines a fixed interface and reference quantum behavior. A
repair must (i) parse and construct the required quantum program in the target framework, (ii) execute successfully under the configured simulator, and (iii) reproduce the expected quantum behavior. Measurement distributions are normalized to a common logical bit ordering and compared with
the reference using KL divergence. Count vectors are converted directly to
relative frequencies without additive pseudo-count smoothing; zero
probabilities are clipped after normalization using $\epsilon=10^{-12}$. A
repair is accepted when KL divergence is strictly below $0.05$.

The threshold follows the measurement-based evaluation
convention used in QuanBench+~\citep{QuanBenchPlus}.
The latter reports a 99.7th-percentile KL divergence
of approximately 0.048 from repeated finite-shot
reference executions, motivating the selected cutoff.
Our correctness criterion is defined under the specified
measurement-output contract and does not establish
full quantum-state or unitary equivalence. In particular,
behavioral differences not exposed by the tested
measurement bases, inputs, or parameters may remain undetected.

All candidates use 16,384 simulator shots, random seed 12,345, the same
normalization procedure, and the same threshold. Invalid outputs, including
programs constructing no meaningful quantum computation, are failures. Full
evaluator details appear in Appendix~\ref{app:evaluator}.

\section{Results}
\label{sec:results}

We organize results around four research questions. Unless stated otherwise,
repair success means passing the criterion of
Section~\ref{sec:evaluation}.

\subsection{RQ1: Where Do Existing Debugging Methods Struggle?}

RQ1 examines Self-Debugging, LDB, RING, NL-Debugging, and QBugLM without QuRepair, aggregating outcomes by framework and fault type.

\paragraph{Framework difficulty.}
Qiskit has the highest average aggregate repair success across the five existing methods at 45.92\%, followed by Cirq at 35.28\% and PennyLane at 28.3\%. OpenQASM is the most difficult framework at 19.86\%. OpenQASM is the lowest for every method except Self-Debugging, for which PennyLane is lower.

\paragraph{Fault-type difficulty.}
Table~\ref{tab:fault_difficulty} compares QuRepair with
the strongest baseline for each local and API fault category
and for each family of the 25-task quantum-semantic cohort,
providing a category-level view of repair difficulty
and the gains achieved by QuRepair.

\begin{table*}[t]
\centering
\caption{Fault-category repair success on the 152-task benchmark. QuRepair values correspond to the reported 382/608 full-benchmark result in Table~\ref{tab:main_results}. Local/API operator baseline entries are retained as reported; semantic-family rows use the 25-task cohort classification.}
\label{tab:fault_difficulty}

\footnotesize
\setlength{\tabcolsep}{5pt}
\begin{tabular}{@{}llrr@{}}
\toprule
Fault category & Best baseline & QuRepair & $\Delta$ \\
\midrule
\multicolumn{4}{@{}l}{\textit{Local / API faults}} \\
\midrule
Operand swap$^\dagger$
 & LDB (75.0) & 75.0 & 0.0 \\
API wrong arity
 & QBugLM (78.3) & \textbf{85.0} & +6.7 \\
Duplicate operation
 & QBugLM (84.7) & 81.9 & -2.8 \\
Qubit replacement
 & RING/QBugLM (57.5) & \textbf{60.0} & +2.5 \\
API wrong name
 & RING (87.5) & \textbf{100.0} & +12.5 \\
Measurement deletion$^\dagger$
 & RING (100.0) & 87.5 & -12.5 \\
Gate replacement
 & LDB (43.2) & 43.2 & 0.0 \\
X-gate error
 & QBugLM (47.7) & \textbf{50.0} & +2.3 \\
Gate insertion
 & QBugLM (52.8) & \textbf{56.9} & +4.1 \\
Gate deletion
 & RING (39.1) & \textbf{56.3} & +17.2 \\
Parameter mutation
 & RING (50.0) & \textbf{62.5} & +12.5 \\
API wrong conditional
 & LDB/RING (33.3) & \textbf{50.0} & +16.7 \\
Measurement insertion$^\ddagger$
 & RING (50.0) & 25.0 & -25.0 \\
\midrule
\multicolumn{4}{@{}l}{\textit{Quantum-semantic cohort (25 tasks / 100 jobs; entries: \% (passed/jobs))}} \\
\midrule
QFT-region corruption (2 tasks)
 & LDB (87.5, 7/8) & 50.0 (4/8) & -37.5 \\
Basis-conversion error (2 tasks)
 & LDB (62.5, 5/8) & \textbf{87.5 (7/8)} & +25.0 \\
Reset removal (1 task)
 & LDB/QBugLM (50.0, 2/4) & \textbf{75.0 (3/4)} & +25.0 \\
Phase-rotation error (1 task)
 & LDB/RING/SD/QBugLM (25.0, 1/4) & \textbf{50.0 (2/4)} & +25.0 \\
Qubit-ordering error (3 tasks)
 & LDB/RING (25.0, 3/12) & \textbf{50.0 (6/12)} & +25.0 \\
Measurement permutation (1 task)
 & LDB (50.0, 2/4) & 50.0 (2/4) & 0.0 \\
Relative-phase error (12 tasks)
 & QBugLM (22.9, 11/48) & \textbf{68.8 (33/48)} & +45.9 \\
Noncommuting operation-order error (3 tasks)
 & RING (16.7, 2/12) & 16.7 (2/12) & 0.0 \\
\cmidrule(l){1-4}
Semantic cohort, all 25 tasks
 & QBugLM (22.0, 22/100) & \textbf{59.0 (59/100)} & +37.0 \\
\bottomrule
\end{tabular}

\smallskip
\begin{minipage}{0.95\textwidth}
\footnotesize
$^\dagger$ Two tasks; $^\ddagger$ one task. Best baseline: the strongest of LDB, RING, QBugLM, Self-Debugging (SD), and NL-Debugging for that category, with ties listed; $\Delta$ uses the displayed rounded percentages. For the local/API rows, the best baseline is retained as originally reported for each operator. Pooled over the five baselines, the semantic cohort is repaired in 69/500 jobs (13.8\%).
\end{minipage}
\end{table*}

\paragraph{Fault-category comparison.}
Under the 105/22/25-task cohort grouping, QuRepair's category totals are 250/420 local, 73/88 API, and
59/100 semantic successes, summing to 382/608. Existing methods struggle most on the quantum-semantic
cohort: pooled over the five baselines, they repair 13.8\% of its jobs (69/500), and only 5.0\% of the
relative-phase (12/240) and noncommuting operation-order (3/60) jobs. The strongest single baseline on the
cohort, QBugLM, repairs 22/100 semantic jobs, against 59/100 for QuRepair. Across the eight semantic
families, QuRepair leads the strongest baseline in five, ties in two (measurement permutation and
noncommuting operation order), and trails LDB on QFT-region corruption (4/8 vs.\ 7/8); its largest gain
is on relative-phase errors (33/48 vs.\ 11/48 for QBugLM). On the 13 local and API categories, it leads in eight, ties in two, and trails in three. The 100 semantic jobs correspond to 25 distinct logical tasks, each implemented across four frameworks, rather than 100 independent task designs. Twelve tasks belong to the seven-qubit Steane-code family, while several other fault categories contain only one to three tasks. Family-level results should therefore be interpreted cautiously (Appendix~\ref{app:programs}).

\paragraph{Answer to RQ1.}
\textbf{Existing methods vary substantially across frameworks and fault types: OpenQASM is the hardest target for four of the five methods, and quantum-semantic faults are the hardest category, with 13.8\% pooled baseline success overall and 5.0\% on relative-phase and noncommuting operation-order errors.}

\subsection{RQ2: Does Quantum-Specific Information Improve Repair?}\label{sec:rq2}

\begin{table}[h]
\centering
\small
\caption{Repair success (\%) by framework under the primary model on the selected 152-task subset.}
\label{tab:main_results}
\begin{tabular}{lccccc}
\toprule
Method & Qiskit & Cirq & PennyLane & OpenQASM & Overall \\
\midrule
NL-Debugging & 9.2 & 23.7 & 11.2 & 7.2 & 12.8 \\
Self-Debugging & 26.3 & 23.7 & 15.8 & 18.4 & 21.1 \\
LDB & 53.3 & 40.8 & 27.0 & 19.1 & 35.0 \\
RING & 77.0 & 48.7 & 40.1 & 17.1 & 45.7 \\
QBugLM & 63.8 & 39.5 & 47.4 & 37.5 & 47.04 \\ 
\textbf{QuRepair (ours)} & \textbf{77.63} & \textbf{70.4} & \textbf{65.79} & \textbf{37.5} & \textbf{62.83} \\
\bottomrule
\end{tabular}
\end{table}

As Table~\ref{tab:main_results} shows, QuRepair achieves 62.83\% overall repair success versus 47.04\% for QBugLM, the strongest baseline, a 15.79-point gain (McNemar test over the 608 paired jobs, $p<0.001$). It is best on Qiskit, Cirq, and PennyLane and ties QBugLM on OpenQASM; the largest gain is on Cirq (+21.7 points over RING), while on Qiskit it leads RING by a single task. The reported 382/608 successful repairs come from one complete evaluation across all four frameworks.

QuRepair is also efficient. Successful runs use 1.33 repair iterations on average, and QuRepair has the lowest mean pipeline time per job (35.9\,s) and per successful repair (57.1\,s, i.e., total time divided by successes; Appendix~\ref{app:results}). Token use is reported in Appendix~\ref{app:results}.

\paragraph{Inference cost.}

QuRepair incurs a recorded cost of \$37.57, compared with
\$139.00 for QBugLM, the strongest baseline overall.
Thus, QuRepair achieves 15.79 percentage points higher
repair success at approximately 73\% lower recorded cost.
RING is the least expensive method (\$8.06), but achieves
lower repair success (45.7\% Top@3 versus 62.83\%).
These figures represent observed costs rather than
experimentally matched inference budgets, and should
therefore be interpreted as system-level comparisons.

\subsubsection{Ablation Study}
\label{sec:ablation}

We ablate each evidence channel individually and evaluate two
diagnosis-stage alternatives: GPT-4o diagnosis instead of Jev,
and no diagnosis stage, with the evidence passed directly to
the repair LLM. All configurations use the same 608 instances,
GPT-4o~\citep{gpt4o} for repair, five attempts, evaluation
feedback, and evaluation protocol. The full configuration uses
Jev~1.13~\citep{jev} for diagnosis and achieves 382/608 (62.83\%).
We use this original full-configuration run as the reference
for both the evidence-channel ablations and the diagnosis-stage
comparisons. Paired over the same 608 jobs, the difference between the full and no-diagnosis configurations is not statistically significant (exact McNemar $p=0.285$; 95\% CI [-1.34, 5.29] points). The Jev-based configuration shows more evident advantages in recorded inference cost and pipeline time.

Unlike the direct-repair baseline of Figure~\ref{fig:model_generalization}, the no-diagnosis ablation keeps the evidence channels, five attempts, and feedback, removing only the diagnosis stage.

As Table~\ref{tab:diagnosis_controls} (Appendix~\ref{app:ablation_details}) shows,
the no-diagnosis configuration records 370/608 successes
(60.86\%), compared with 382/608 (62.83\%) for full
QuRepair, a descriptive difference of 1.97 percentage
points (12 jobs). The no-diagnosis configuration has a
recorded cost of \$41.56 and mean pipeline time of
47.60\,s per instance. The full configuration also has
9.6\% lower recorded inference cost and 24.6\% lower
average pipeline time than the direct evidence-to-repair
configuration. Replacing Jev with GPT-4o diagnosis
reduces success by 3.95 points (24 repairs), while
increasing recorded cost from \$37.57 to \$83.94.
Even under this replacement, repair success remains
above QBugLM (58.88\% versus 47.04\%).
These comparisons reflect the tested pipeline
configurations rather than equalized inference budgets.

\paragraph{Component ablations.} Paired against the 382/608 full-configuration run on the same 608 jobs (exact two-sided McNemar tests; paired Wald confidence intervals), only removing the quantum-semantic layer has a statistically distinguishable effect: success falls to 337/608 (a 7.40-point drop, 95\% CI [4.18, 10.62], $p<0.001$; 74 vs.\ 29 discordant jobs). Removing API evidence (378/608), circuit rendering (374/608), or the linter (377/608) changes success by at most eight jobs, with confidence intervals that include zero. The semantic-layer ablation also removes semantic-rule inputs from Jev's state and repair-side semantic inspection text, so it removes a compound evidence pathway rather than one prompt field. Appendix~\ref{app:ablation_details} gives the full paired table and test details.

\subsubsection{Sensitivity of the Correctness Criterion}
\label{sec:evaluation_sensitivity}

We examine the sensitivity of the results to the
KL-divergence cutoff and simulator randomness.
First, we reevaluate the saved repairs from QuRepair
and QBugLM under four KL thresholds, without
rerunning the repair pipelines.

At cutoffs of 0.01, 0.025, 0.05, and 0.10, QuRepair succeeds on 62.01\%, 62.83\%, 62.83\%, and 62.83\% of the 608 instances and QBugLM on 46.38\%, 46.38\%, 47.04\%, and 47.04\%, a margin of 15.63 to 16.45 points. Tightening
the threshold from 0.05 to 0.01 reduces QuRepair's
success by only 0.82 percentage points (five cases),
while preserving an advantage of more than 15 points
over QBugLM. None of the retained injected faulty
programs becomes accepted under the tested cutoffs,
including 0.10.

To assess simulator-seed sensitivity, we reevaluate all 608 saved QuRepair outputs using five fresh seeds, holding the repaired programs, archived reference distributions, and 16,384 shots fixed. Success ranges from 60.20\% to 60.86\% (mean 60.59\%), compared with 62.83\% under the original seed. The mean decrease is 2.24 percentage points.

\paragraph{Answer to RQ2:}
\textbf{QuRepair achieves 62.83\% overall repair success, 15.79 points above the strongest baseline; it is best on three of four frameworks, ties on OpenQASM, and is the fastest method. Among its four evidence channels, only removing the quantum-semantic layer has a statistically distinguishable effect. This is a system-level comparison: unlike QBugLM, QuRepair receives coarse runtime-failure feedback between attempts. Therefore, the 15.79-point margin cannot be attributed solely to structured diagnosis or quantum-semantic evidence.}

\subsection{RQ3: Do the Conclusions Generalize?}

We evaluate generalization along two dimensions: transfer to real-world faults
and robustness across different underlying language models.

\paragraph{Generalization Dataset.}

\begin{figure}[h]
    \centering
    \begin{tikzpicture}
    \begin{axis}[
        width=0.96\linewidth,
        height=1.75in,
        xmin=0.6, xmax=4.4,
        ymin=0,
        ymax=100,
        ytick={0,20,40,60,80,100},
        ylabel={Repair success (\%)},
        xlabel={Model (ordered by capability)},
        xtick={1,2,3,4},
        xticklabels={Qwen3-8B, GPT-4o, Claude Sonnet 4, Gemini 3.8 Flash},
        tick label style={font=\scriptsize},
        label style={font=\small},
        ymajorgrids=true,
        grid style={dashed, gray!40},
        mark size=2pt,
        legend style={
            at={(0.02,0.97)},
            anchor=north west,
            font=\scriptsize,
            draw=none,
            fill=white,
            fill opacity=0.8,
            text opacity=1
        },
        legend cell align=left
    ]

    \addplot[mark=*, thick] coordinates {
        (1,48.19)
        (2,62.83)
        (3,70.23)
        (4,91.61)
    };
    \addlegendentry{QuRepair}

    \addplot[mark=square*, thick, dashed] coordinates {
        (1,32.40)
        (2,35.86)
        (3,56.25)
        (4,85.03)
    };
    \addlegendentry{Direct repair}

    \end{axis}
    \end{tikzpicture}
    \caption{Repair success of QuRepair and direct repair
    across underlying language models on the 152-task benchmark. Models are ordered by overall capability. Gemini~3.8 Flash uses different generation settings (Appendix~\ref{app:models}).}
    \label{fig:model_generalization}
\end{figure}
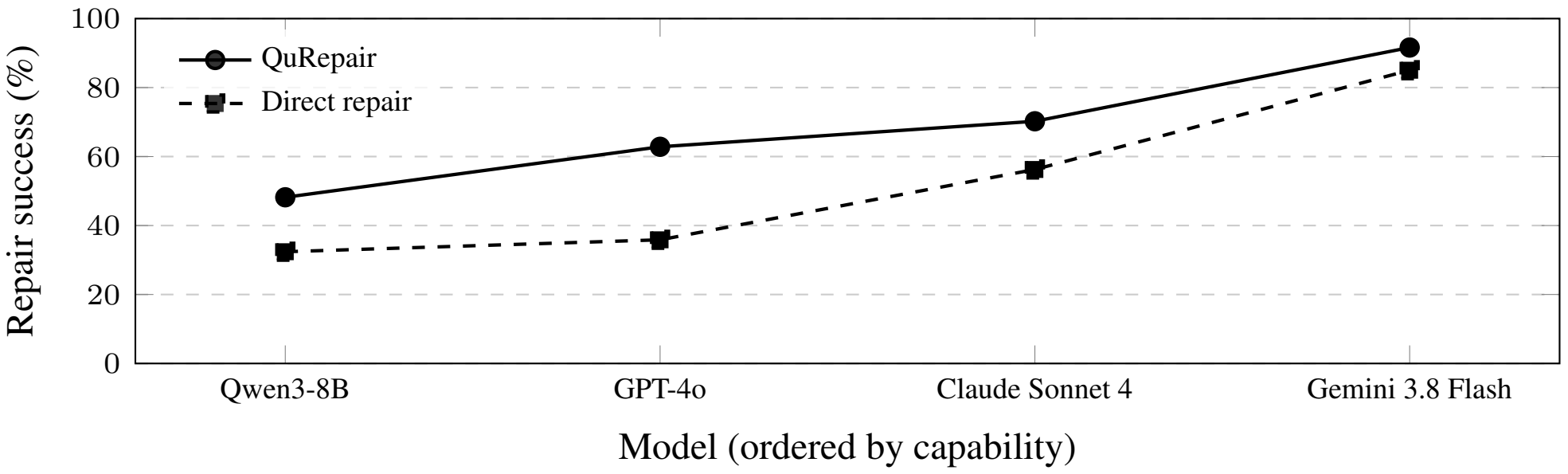

To evaluate generalization beyond our controlled injection benchmark, we apply all debugging pipelines to the selected Bugs4Q-Robust~\citep{bugs4qrobust} instances and assess repairs using their official tests.
Our pipeline achieves a repair success rate of 72.4\%, compared with
62.1\% for the strongest baseline pipeline under the same setting (21 vs.\ 18 of 29 tasks, a margin too small to be conclusive on its own). These results
show that the proposed approach remains effective when the fault source changes
from matched, synthetically injected mutations to independently collected
real-world Qiskit bugs. Details
about the Bugs4Q-Robust subset, pipeline adaptations, and evaluation configuration are
provided in Appendix~\ref{app:bugs4q}.
\paragraph{Different language models.}
To evaluate whether QuRepair depends on a
particular language model, we repeat the evaluation on the same 152-task
benchmark using Qwen 3 8B~\citep{qwen3}, Claude Sonnet~4~\citep{claude4},
and Gemini~3.8 Flash~\citep{gemini38}. We compare the complete pipeline against
a direct-repair baseline, where the model receives only the debugging task and
the faulty source code without any additional quantum-specific evidence. The
results in Figure~\ref{fig:model_generalization} show repair success across
models for both settings.

QuRepair reaches
48.19\% with Qwen3-8B, 62.83\% with GPT-4o, 70.23\%  with Claude Sonnet 4, and 91.61\% with Gemini 3.8 Flash, and improves over direct repair for every model, so its benefit is not tied to one repair model. Because direct repair also lacks QuRepair’s iterations and feedback, this gap reflects the full procedure rather than the evidence alone.

Ordered from lower to higher overall capability, repair success follows a broadly increasing and approximately linear trend, suggesting that QuRepair benefits from stronger repair models, with Jev held fixed.

\paragraph{Answer to RQ3:}
\textbf{QuRepair remains effective on real-world Bugs4Q-Robust faults and
across all evaluated models.}

\subsection{RQ4: Benchmark Design and Cross-Framework Control}
\label{sec:rq4_results}

As discussed in Sections~\ref{sec:introduction} and~\ref{sec:related_work}, real-bug benchmarks such as Bugs4Q~\citep{bugs4q} are Qiskit-only and do not provide matched fault groups, and existing mutation tools are tied to one framework~\citep{mutq,MutationTestingQuantumPrograms}; identical textual operators are neither always expressible nor equivalent across the four frameworks.

Our benchmark therefore aligns logical fault groups rather than textual edits.
For non-API faults, we mutate the canonical Qiskit source and retain the group
only when the mutation survives generation and validation in all four targets.
API faults instead use aligned framework-specific source mutations because the
framework APIs have no common source representation. This design controls fault
composition across frameworks, while Bugs4Q-Robust in RQ3 separately tests external
validity. This control makes the RQ1 framework gaps interpretable: every framework receives the same fault groups, so the 26-point Qiskit--OpenQASM spread cannot stem from fault composition (Section~\ref{sec:discussion}).

\paragraph{Answer to RQ4:}
\textbf{Neither existing real-bug benchmarks nor existing mutation techniques alone provide matched multi-framework faults; we align non-API faults by canonical-source mutation with validated translation and API faults by matched framework-specific edits, and use Bugs4Q-Robust separately for external validity.}

\section{Discussion and Future Work}
\label{sec:discussion}

\paragraph{Interpretation.}
The framework differences in RQ1
should not be interpreted as intrinsic rankings of the languages themselves,
because source representation, available diagnostics, and baseline adaptations
also differ.

We expect existing methods to be most informative when faults produce clear syntax, API,
construction, or framework errors. When a circuit remains legal and
structurally plausible but semantically incorrect, conventional execution
feedback provides little localization evidence. QuRepair supplies this missing evidence: linter and semantic-rule diagnostics flag suspicious operation patterns, API evidence exposes invalid calls, and the circuit rendering exposes operation order, operands, and parameters. Consistent with this, QuRepair retains most of its Qiskit performance on Cirq and PennyLane (70.4\% and 65.8\% vs.\ 77.6\%), where the best baselines fall to 48.7\% and 47.4\%. OpenQASM has the lowest overall repair success, possibly because its lower-level representation obscures the algorithmic cues needed for semantic repair.

{Self-Debugging (21.1\%) and NL-Debugging (12.8\%) fall well below direct repair with the same model (35.9\%; Figure~\ref{fig:model_generalization}), and LDB (35.0\%) roughly matches it. Self-Debugging stops once the model declares a legal, plausible circuit correct, and NL-Debugging regenerates from a sketch that can drop exact angles, qubit indices, and operation order.}

{Regarding controls, all methods generate code with the same LLM, and iterative methods observe at most the evaluator's verdict and coarse failure information between attempts; QuRepair also queries Jev, yet is the fastest method per job and per repair (Appendix~\ref{app:results}). The closest comparison is QBugLM, which shares the localize-then-repair structure and five-attempt limit but receives only a binary verdict, whereas QuRepair also receives runtime-failure feedback (Appendices~\ref{app:quantum_aware} and~\ref{app:qbuglm}); QuRepair outperforms it by 15.79 points.}

\paragraph{Limitations.}
Fault injection trades ecological realism for experimental control, so the controlled benchmark does not estimate the natural frequency of quantum-software bug types. We therefore evaluate separately on Bugs4Q-Robust to reduce dependence on our own injection procedure. This external check is itself limited because Bugs4Q-Robust is centered on Qiskit and does not provide an equivalent real-bug corpus
for Cirq, PennyLane, and OpenQASM~\citep{bugs4q}. The MQT-based programs also emphasize algorithmic circuits rather than large hybrid quantum-classical applications.

Our evaluation establishes correctness only under the specified
measurement-output contract, not full quantum-state or unitary
equivalence. Consequently, faults that do not affect the tested
measurement distributions, including certain phase differences,
may remain undetected, and we do not quantify how often accepted repairs retain such differences. Finite-shot execution also introduces
statistical uncertainty near the semantic threshold, as reflected
in the simulator-seed sensitivity analysis. QuRepair uses an externally developed typed decision model (Jev). Its architecture and training details are not disclosed, limiting mechanistic interpretation of its contribution; our analysis therefore focuses on its empirical contribution to the repair pipeline. The semantic-layer ablation removes a compound pathway rather than one prompt feature. The ablations also do not assess interactions among evidence channels or generalization to other diagnosis models. Moreover, inference budgets were not equalized, so the reported cost and performance differences characterize the
evaluated configurations rather than strictly fixed-budget
comparisons. This feedback difference means that the comparison reflects the complete pipelines rather than isolating the contribution of quantum-semantic evidence or structured diagnosis alone. Finally, the classical baselines needed adaptation to quantum programs; we keep their defining mechanisms and document deviations (Appendix~\ref{app:recipes}), but they are not identical to the original systems.

\paragraph{Future work.}
Larger real-bug collections would strengthen generalization evaluation, and QuRepair could extend to hybrid programs, dynamic circuits, and hardware- and noise-related failures. Evaluation could also use exact output-state comparison or formal equivalence checking.

\section*{Acknowledgments}
This work was supported by the Vertical Integrated Project
and the Center Incubator Program of the Maroun Semaan
Faculty of Engineering and Architecture (MSFEA) at the
American University of Beirut (AUB).

\section*{AI Use Statement}

Generative AI tools were used to assist with software implementation and
manuscript drafting and editing, including improving readability. Generative AI
was not used for ideation, experiment design, or interpretation of experimental
results. The conceptual design of the proposed debugging method, the
experimental methodology, and the interpretation of the results were developed
and verified by the authors. Generative AI was not used to generate the
synthetic faulty artifacts or to design, select, or validate the fault-injection
instances used in the benchmark. The synthetic benchmark was constructed
through the authors' deterministic fault-injection methodology and independently
validated before inclusion. All AI-assisted code, citations, and manuscript
content were reviewed and verified by the authors. Experimental implementations
were tested against the evaluation procedures described in the paper. The
authors take responsibility for the final content of this work, including all
text, claims, code, and artifacts produced with the assistance of generative
AI. Separately, LLMs are the object of study in this work; their use as repair
models is described in Sections~\ref{sec:recipes} and
\ref{sec:experimental_setup}.

\section*{Reproducibility Statement}
All implementations, evaluation scripts, benchmark
construction code, and configuration files are publicly
available at \url{https://github.com/JawadKotaichh/qurepair}. The submission provides
sufficient detail to reproduce the setup: QuRepair and the baseline adaptations,
with key prompts (Appendices~\ref{app:quantum_aware}--\ref{app:recipes}), benchmark
construction, mutation procedures, and validation
(Appendices~\ref{app:programs}--\ref{app:mutation_validation}), evaluation
criteria (Appendix~\ref{app:evaluator}), and model configurations
(Appendix~\ref{app:models}). Jev, like the other models, is publicly accessible
through OpenRouter.

\bibliography{final_references}

@article{Hou24,
author = {Hou, Xinyi and Zhao, Yanjie and Liu, Yue and Yang, Zhou and Wang, Kailong and Li, Li and Luo, Xiapu and Lo, David and Grundy, John and Wang, Haoyu},
journal = {ACM Transactions on Software Engineering and Methodology},
pages = {1--79},
title = {Large Language Models for Software Engineering: A Systematic Literature Review},
volume = {33},
year = {2024}
}

@article{Paltenghi22,
author = {Paltenghi, Matteo and Pradel, Michael},
journal = {Proceedings of the ACM on Programming Languages},
number = {OOPSLA1},
pages = {1--27},
title = {Bugs in Quantum Computing Platforms: An Empirical Study},
volume = {6},
year = {2022}
}

@inproceedings{Luo22,
author = {Luo, Junjie and Zhao, Pengzhan and Miao, Zhongtao and Lan, Shuhan and Zhao, Jianjun},
booktitle = {2022 IEEE International Conference on Software Analysis, Evolution and Reengineering (SANER)},
pages = {1239--1246},
title = {A Comprehensive Study of Bug Fixes in Quantum Programs},
year = {2022}
}

@article{Garcia23,
author = {Garc{\'i}a de la Barrera, Antonio and others},
journal = {Journal of Software: Evolution and Process},
title = {Quantum Software Testing: State of the Art},
year = {2023}
}

@article{MQT,
  title        = {{{MQT Bench}}: {Benchmarking Software and Design Automation Tools for Quantum Computing}},
  shorttitle   = {{MQT Bench}},
  author       = {Quetschlich, Nils and Burgholzer, Lukas and Wille, Robert},
  year         = {2023},
  journal      = {{Quantum}},
  volume       = {7},
  pages        = {1062},
  doi          = {10.22331/q-2023-07-20-1062},
  note         = {{{MQT Bench}} is available at \url{https://mqt-bench.app/}},
  eprint       = {2204.13719},
  eprinttype   = {arxiv}
}

@inproceedings{Pham26,
author = {Pham, An B. B. and Nguyen, Hoa T. and Usman, Muhammad},
booktitle = {2026 IEEE International Conference on Quantum Software (QSW)},
pages = {185--191},
title = {{QBugLM}: An Agentic Benchmarking Framework for LLM-Based Quantum Software Debugging},
year = {2026}
}

@inproceedings{selfdebugging,
author = {Chen, Xinyun and Lin, Maxwell and Schaerli, Nathanael and Zhou, Denny},
booktitle = {International Conference on Learning Representations},
title = {Teaching Large Language Models to Self-Debug},
year = {2024}
}

@inproceedings{ldb,
author = {Zhong, Li and Wang, Zilong and Shang, Jingbo},
booktitle = {Findings of the Association for Computational Linguistics: ACL 2024},
pages = {851--870},
publisher = {Association for Computational Linguistics},
title = {Debug like a Human: A Large Language Model Debugger via Verifying Runtime Execution Step by Step},
year = {2024}
}

@inproceedings{ring,
author = {Joshi, Harshit and Cambronero Sanchez, Jos{\'e} and Gulwani, Sumit and Le, Vu and Verbruggen, Gust and Radi{\v{c}}ek, Ivan},
booktitle = {Proceedings of the AAAI Conference on Artificial Intelligence},
pages = {5131--5140},
title = {Repair Is Nearly Generation: Multilingual Program Repair with LLMs},
volume = {37},
year = {2023}
}

@inproceedings{nldebugging,
author = {Zhang, Weiming and Li, Qingyao and Dai, Xinyi and Chen, Jizheng and Du, Kounianhua and Liu, Weiwen and Wang, Yasheng and Tang, Ruiming and Yu, Yong and Zhang, Weinan},
booktitle = {Proceedings of the 2025 Conference on Empirical Methods in Natural Language Processing},
pages = {1533--1549},
publisher = {Association for Computational Linguistics},
title = {{NL}-Debugging: Exploiting Natural Language as an Intermediate Representation for Code Debugging},
year = {2025}
}

@article{TestingDebuggingQuantumPrograms,
author = {Ramalho, Neilson Carlos Leite and de Souza, Higor Amario and Chaim, Marcos Lordello},
journal = {ACM Transactions on Software Engineering and Methodology},
number = {5},
pages = {1--46},
title = {Testing and Debugging Quantum Programs: The Road to 2030},
volume = {34},
year = {2025}
}

@inproceedings{IdentifyingBugPatterns,
author = {Zhao, Pengzhan and Zhao, Jianjun and Ma, Lei},
booktitle = {2021 IEEE/ACM 2nd International Workshop on Quantum Software Engineering (Q-SE)},
pages = {16--21},
title = {Identifying Bug Patterns in Quantum Programs},
year = {2021}
}

@article{MutationTestingQuantumPrograms,
author = {Fortunato, Daniel and Campos, Jos{\'e} and Abreu, Rui},
journal = {IEEE Transactions on Quantum Engineering},
pages = {1--17},
title = {Mutation Testing of Quantum Programs: A Case Study With Qiskit},
volume = {3},
year = {2022}
}

@article{LintQ,
author = {Paltenghi, Matteo and Pradel, Michael},
journal = {Proceedings of the ACM on Software Engineering},
number = {FSE},
pages = {2144--2166},
title = {Analyzing Quantum Programs with {LintQ}: A Static Analysis Framework for {Qiskit}},
volume = {1},
year = {2024}
}

@article{QuantumEquivalenceChecking,
author = {Long, Peixun and Zhao, Jianjun},
journal = {Journal of Systems and Software},
pages = {112000},
title = {Equivalence, Identity, and Unitarity Checking in Black-Box Testing of Quantum Programs},
volume = {211},
year = {2024}
}

@inproceedings{BenchmarkingTheBenchmarks,
author = {Feng, Yunhe and Yang, Xiaokun and Sha, Kewei and Ding, Junhua},
booktitle = {2026 IEEE 19th Dallas Circuits and Systems Conference (DCAS)},
title = {Benchmarking the Benchmarks for Quantum Code Generation with LLMs},
year = {2026}
}

@inproceedings{QCoderBenchmark,
author = {Mikuriya, Taku and Ishigaki, Tatsuya and Kawarada, Masayuki and Minami, Shunya and Kadowaki, Tadashi and Suzuki, Yohichi and Naito, Soshun and Takada, Shunya and Kato, Takumi and Basseda, Tamotsu and Yamada, Reo and Takamura, Hiroya},
booktitle = {Proceedings of the 18th International Natural Language Generation Conference},
pages = {743--752},
publisher = {Association for Computational Linguistics},
title = {{QCoder Benchmark}: Bridging Language Generation and Quantum Hardware through Simulator-Based Feedback},
year = {2025}
}

@misc{jev,
  author       = {{TypeSafe AI}},
  title        = {Jev: A Non-Autoregressive Typed Decision Model},
  howpublished = {\url{https://typesafe.ai}},
  year         = {2026}
}

@inproceedings{QHackBench,
author = {Basit, Abdul and Shao, Minghao and Asif, Muhammad Haider and Innan, Nouhaila and Kashif, Muhammad and Marchisio, Alberto and Shafique, Muhammad},
booktitle = {2025 IEEE International Conference on Quantum Artificial Intelligence (QAI)},
pages = {316--322},
title = {{QHackBench}: Benchmarking Large Language Models for Quantum Code Generation Using {PennyLane} Hackathon Challenges},
year = {2025}
}

@inproceedings{QuanBenchPlus,
author = {Slim, Ali and Hamieh, Haydar and Kotaich, Jawad and Ghosn, Yehya and Chehimi, Mahdi and Mohanna, Ammar and Hammoud, Hasan Abed Al Kader and Ghanem, Bernard},
booktitle = {ICLR 2026 Workshop on I Can't Believe It's Not Better},
title = {{QuanBench+}: A Unified Multi-Framework Benchmark for {LLM}-Based Quantum Code Generation},
year = {2026}
}

@inproceedings{mutq,
  author    = {Fortunato, Alvise and Pecorelli, Fabiano and Palomba, Fabio and De Lucia, Andrea},
  title     = {MutQ: Mutation Testing for Quantum Programs},
  booktitle = {IEEE International Conference on Software Analysis, Evolution and Reengineering (SANER)},
  pages     = {567--571},
  year      = {2024}
}

@misc{gemini38,
  author       = {{Google DeepMind}},
  title        = {Gemini 3.8 Flash},
  year         = {2026},
  month        = sep,
  howpublished = {Model Card},
  url          = {https://deepmind.google/models/model-cards/gemini-3-8-flash/}
}

@misc{claude4,
  author       = {{Anthropic}},
  title        = {System Card: Claude Opus 4 \& Claude Sonnet 4},
  year         = {2025},
  month        = may,
  url          = {https://www-cdn.anthropic.com/4263b940cabb546aa0e3283f35b686f4f3b2ff47.pdf}
}

@misc{qwen3,
  author       = {{Qwen Team}},
  title        = {Qwen3 Technical Report},
  year         = {2025},
  eprint       = {2505.09388},
  archivePrefix = {arXiv},
  primaryClass = {cs.CL},
  url          = {https://arxiv.org/abs/2505.09388}
}

@misc{gpt4o,
  author       = {{OpenAI}},
  title        = {GPT-4o System Card},
  year         = {2024},
  month        = aug,
  howpublished = {System Card},
  url          = {https://openai.com/index/gpt-4o-system-card/}
}

@inproceedings{feng2020codebert,
  title     = {{CodeBERT}: A Pre-Trained Model for Programming and Natural Languages},
  author    = {Feng, Zhangyin and Guo, Daya and Tang, Duyu and Duan, Nan and Feng, Xiaocheng and Gong, Ming and Shou, Linjun and Qin, Bing and Liu, Ting and Jiang, Daxin and Zhou, Ming},
  booktitle = {Findings of the Association for Computational Linguistics: EMNLP 2020},
  pages     = {1536--1547},
  year      = {2020},
  publisher = {Association for Computational Linguistics},
  doi       = {10.18653/v1/2020.findings-emnlp.139}
}

@inproceedings{codeql,
  title     = {{QL}: Object-Oriented Queries on Relational Data},
  author    = {Avgustinov, Pavel and de Moor, Oege and Jones, Michael Peyton
               and Sch{\"a}fer, Max},
  booktitle = {Proceedings of the 30th European Conference on
               Object-Oriented Programming (ECOOP)},
  series    = {Leibniz International Proceedings in Informatics},
  volume    = {56},
  pages     = {2:1--2:25},
  year      = {2016},
  publisher = {Schloss Dagstuhl--Leibniz-Zentrum f{\"u}r Informatik},
  doi       = {10.4230/LIPIcs.ECOOP.2016.2},
  url       = {https://doi.org/10.4230/LIPIcs.ECOOP.2016.2}
}

@article{bugs4qrobust,
  title={On the Reproducibility of Quantum Software Defect Datasets: A Case Study of Bugs4Q},
  author={Ohto, Haruto and Ishimoto, Yuta and Matsumoto, Shinsuke and Kusumoto, Shinji},
  journal={arXiv preprint arXiv:2606.27124},
  year={2026}
}

@article{bugs4q,
author = {Zhao, Pengzhan and Miao, Zhongtao and Lan, Shuhan and Zhao, Jianjun},
journal = {Journal of Systems and Software},
pages = {111805},
title = {{Bugs4Q}: A Benchmark of Existing Bugs to Enable Controlled Testing and Debugging Studies for Quantum Programs},
volume = {205},
year = {2023}
}
\bibliographystyle{iclr2027_conference}

\appendix
\newpage
\section{QuRepair: Full Specification}
\label{app:quantum_aware}

\paragraph{Overview.}
QuRepair is our proposed quantum-program repair framework. Unlike previously published debugging pipelines, it is designed around a
quantum-specific evidence generation layer combined with a Jev-based diagnosis
stage and an LLM repair stage. Each iteration operates on the current candidate
program. Evidence is regenerated from the current source, Jev identifies likely
faults from the available evidence, and a repair model generates a complete
same-framework candidate that is evaluated by the shared quantum evaluator.

The evaluated configuration permits at most five repair iterations. Let
$C_0$ denote the original faulty program. Iteration $i$ analyzes $C_{i-1}$ and
produces candidate $C_i$. If $C_i$ fails evaluation, it becomes the source for
iteration $i+1$. Source-derived diagnostics, API evidence, circuit rendering
when available, and semantic diagnostics are recomputed for the updated
candidate rather than remaining anchored to the original faulty program.

\paragraph{Stage 1: Static quantum-code diagnostics.}
The current program is analyzed by a framework-aware source-level analyzer.
The analyzer identifies suspicious behavior that can be detected from the
program source, including parser issues, framework misuse, dataflow problems,
circuit-construction issues, operation-level inconsistencies, and measurement
related problems. The resulting report is diagnostic only: it highlights
potentially relevant source regions and conditions but does not directly modify
the program.

The normalized report records the framework, diagnostic status, diagnostic
records, available source locations, and analysis errors when applicable.
Diagnostics distinguish strong failures from weaker structural clues. The
analyzer receives neither mutation metadata nor the clean reference program.

\paragraph{Stage 2: API evidence.}
The current source is additionally inspected for framework API usage. This
layer reports API calls that are unavailable or suspicious according to the
configured framework interface. When inspectable, it provides the API name,
availability status, and signature information. The API layer does not provide
full framework documentation and does not directly generate repairs.

API evidence remains useful when circuit construction fails because repair can
continue using source-level diagnostics, API information, semantic rules, task
information, and runtime feedback.

\paragraph{Stage 3: Circuit-level representation.}
When circuit construction succeeds, QuRepair produces a deterministic textual
representation of the quantum computation generated by the current source.
Qiskit circuits are rendered through the configured Qiskit representation,
Cirq circuits through their textual representation, PennyLane circuits through
the configured drawing mechanism, and OpenQASM programs through the configured
adapter.

The circuit representation exposes operation order, operands, parameters, and
measurements while reducing dependence on host-language details. It is derived
from the current candidate program and is therefore treated as evidence about
the implementation rather than correctness information. If construction or
rendering fails, the circuit representation is marked unavailable and the
iteration continues using the remaining evidence channels.

\paragraph{Stage 4: Quantum-semantic evidence.}
Source-derived quantum-semantic diagnostics are generated as part of the
framework-aware analysis pipeline. These diagnostics capture suspicious
quantum-program behaviors such as repeated operations, operations after
measurement, measurement inconsistencies, gate-pattern anomalies, and unusual
qubit participation. In addition, a fixed catalogue of quantum-semantic rules
defines higher-level semantic conditions considered during diagnosis. This
semantic evidence is derived only from the current candidate and does not
contain mutation metadata, clean reference behavior, or expected repairs.

\paragraph{Stage 5: Jev diagnosis.}
Jev~\citep{jev} receives the current source program together with the
framework-aware diagnostics, API evidence, quantum-semantic evidence, and
available execution feedback. It evaluates the applicable semantic rules and
other evidence to produce a structured typed diagnosis identifying the most
likely fault. The circuit-level representation is not supplied to Jev and is
reserved for the subsequent repair stage.

\paragraph{Stage 6: Repair.}
The repair LLM receives the task specification, current source program,
structured Jev diagnosis, execution contract, available circuit representation,
API evidence, runtime feedback, and retry history. It generates a complete same-framework
repair. After failure, the repaired candidate becomes the source for the next
iteration, and all applicable evidence channels are recomputed from the updated
candidate. The process continues for up to five iterations.

\paragraph{Generation configuration.}
The repair model uses temperature $0.0$ and a maximum completion cap of 16,384 tokens, except for Gemini~3.8 Flash (Appendix~\ref{app:models}). Jev requests are typed Decisions API calls and do not use
completion-token limits. Each iteration normally produces one repair completion,
while the number of Jev requests may vary depending on batching and follow-up
requirements.

The dedicated quantum-aware launcher applies a 300-second repair-model timeout.
The pipeline timeout is configured to 1,800 seconds and is checked at iteration
boundaries rather than acting as an external hard interrupt.

No retrieval, example bank, token-log-probability ranking, or multi-candidate
repair generation is used.

\paragraph{Candidate extraction.}
Except for Gemini~3.8 Flash (Appendix~\ref{app:models}), the repair model is instructed to call the repair submission tool exactly once and provide the complete repaired source as the submitted program. Markdown
fence extraction is only a compatibility fallback. The primary expected output
is therefore the submitted complete source program rather than a required
single Markdown block.

If fallback extraction is required, compatible complete-program blocks may be
selected according to the extraction rules implemented by the pipeline. The
presence of multiple code fences does not automatically imply failure if a
valid complete-program block can be identified.

\paragraph{Evaluation feedback and failed-attempt history.}
Each extracted candidate is evaluated once using the shared hidden evaluator.
The clean program, reference distribution, mutation metadata, candidate
distribution, and KL divergence values are never exposed to the repair process.

Runtime failures are converted into feedback available to subsequent
iterations. When a candidate executes but fails the semantic comparison, the
model receives only the available failure information rather than the hidden
reference behavior. Previous failed attempts are summarized and provided as
negative evidence.

\paragraph{Iteration and evidence recomputation.}
QuRepair follows candidate chaining. The original faulty source is used only
for the first iteration. After each failed repair, the successfully extracted
candidate becomes the new source program. Before the next iteration, source
diagnostics, API evidence, circuit rendering when possible, and semantic
diagnostics are recomputed from the latest candidate.

Therefore, the debugging trajectory is a sequence of program revisions:

\[
C_0 \rightarrow C_1 \rightarrow C_2 \rightarrow \cdots
\]

rather than independent repair attempts over a fixed faulty program.

\paragraph{Stopping and failure handling.}
A candidate satisfying the shared semantic evaluator terminates the pipeline
immediately. Otherwise, iterations continue until the five-iteration limit is
reached. If all attempts fail, the latest successfully extracted candidate is
returned.

Parse errors and circuit-construction failures do not automatically terminate
repair. Instead, they are represented as available evidence. Invalid
configuration, missing dependencies, unrecoverable model failures, extraction
failures, and malformed evaluator responses are handled as pipeline failures.

\paragraph{Design rationale.}
QuRepair separates deterministic evidence generation from model-based
reasoning. Static diagnostics expose source-level issues, API evidence captures
framework usage problems, circuit representations expose the implemented
quantum computation when available, and Jev provides structured reasoning over
quantum-specific evidence. Candidate chaining ensures that every subsequent
iteration reasons about the actual program being repaired rather than stale
information from the original faulty source.

\section{Complete Debugging Method Specifications}
\label{app:recipes}

All debugging methods operate on the same task contract: a faulty program, a
natural-language specification, a target framework, and the callable or program
interface expected by the evaluator. The clean reference implementation,
injected mutation identity, and mutation location are never exposed to the
models. Provider retries caused by transient API failures are handled by the
shared LLM wrapper and are not counted as debugging iterations.

For every model call, we store the rendered prompt, raw response, extracted
artifact, model identifier, decoding parameters, input and output token counts,
and finish reason. Code-producing calls are processed by the same
framework-aware extraction utility. Extraction removes presentation formatting
but does not rewrite generated code. Every executable candidate is evaluated by
the common evaluator described in Appendix~\ref{app:evaluator}.

\subsection{Self-Debugging}
\label{app:self_debugging}

Our implementation adapts the explanation-only, or ``rubber-duck,'' variant of
Self-Debugging~\citep{selfdebugging} to the repair of pre-existing faulty
quantum programs. The original generation stage is not reproduced; debugging
begins directly from the faulty program supplied by the common experimental
interface. No clean implementation, reference distribution, mutation type or
location, simulator output, execution error, or evaluator result is exposed to
the model during debugging.

\paragraph{Interaction sequence.}
The initial conversation contains the task specification and faulty source
program. Each debugging turn then consists of two model calls. The first asks
the model to explain the current program:

\begin{quote}
\texttt{Explain the <framework> code above line by line, including every
quantum gate and its effect on the circuit behavior.}
\end{quote}

The second call asks the model to assess the program against the task
specification using the generated explanation. The model must either declare
the current program correct or return a complete replacement. The accepted
response protocol is:

\begin{quote}
\texttt{The code above is correct.}

\medskip
or

\medskip
\texttt{The code above is wrong. Please fix the code.}

\texttt{<complete replacement program>}
\end{quote}

The full conversation history is retained between turns, so a replacement
generated in one turn becomes the current program visible in the following
turn.

\paragraph{Candidate extraction and stopping.}
A ``wrong'' verdict must contain one extractable complete program. For Qiskit,
Cirq, and PennyLane, the implementation accepts a Python-labelled or unlabelled
fenced code block. For OpenQASM, it accepts an OpenQASM-compatible label or an
unlabelled fenced block. Failure to satisfy the response protocol terminates
the method with a pipeline error.

The loop terminates when the model declares the current program correct, when
the response protocol is violated, or when the configured debugging-turn limit
is reached. Each completed turn therefore incurs exactly two model calls. The
experimental configuration uses a maximum of five debugging turns.

\paragraph{Evaluator interaction.}
Self-Debugging receives no execution feedback during the repair process. After
the method terminates, only its final candidate is passed to the common hidden
evaluator described in Appendix~\ref{app:evaluator}. A model declaration that
the program is correct therefore represents internal convergence only and does
not determine experimental repair success. Conversely, a candidate produced at
the turn limit may still pass the final evaluator even if the model never
explicitly declared it correct.

\paragraph{Adaptation from the original method.}
The adaptation preserves the explanation-driven self-debugging mechanism but
changes the surrounding task setting. The original Self-Debugging experiments
begin from model-generated candidate solutions and consider multiple feedback
settings, including execution-based feedback. Our implementation instead begins
from externally supplied faulty quantum programs and consistently uses the
explanation-only setting without debugging-time execution feedback. Final
correctness is determined exclusively by the shared quantum behavioral
evaluator rather than by the model's self-assessment.

\subsection{LDB}
\label{app:ldb}

\paragraph{Adaptation.}
We implement a quantum adaptation of LDB rather than a literal reproduction.
The original method partitions executed classical programs into CFG-derived
basic blocks and exposes the values of in-scope variables before and after each
block. Our adaptation preserves LDB's central structure of intermediate
block-level judgment followed by complete-program regeneration, but replaces
classical basic blocks and variable traces with partitions of quantum operations
and circuit-prefix behavioral summaries.

A direct use of host-language basic blocks was unsuitable for quantum programs.
Classical control-flow boundaries need not correspond to meaningful changes in
the constructed quantum computation, and a single host-language function call
may expand into a large sequence of quantum operations. In preliminary
implementations, retaining this decomposition also produced excessively large
debugging contexts. We therefore perform decomposition at the circuit-operation
level.

\paragraph{Quantum block construction.}
Operations are retained in circuit order and deterministically partitioned into
blocks. A block terminates after a barrier, reset or initialization operation,
classically controlled operation, or a contiguous terminal run of measurements.
Otherwise, a block terminates after ten operations. Every operation belongs to
exactly one block.

These blocks are not CFG basic blocks: the partitioning does not follow
host-language branches, loops, or function boundaries. The ten-operation rule
provides a fallback boundary for unitary regions that contain no explicit
quantum-semantic boundary.

When more than ten blocks are available, the first five and last five are
retained for judgment, following LDB's endpoint-selection strategy. If the
resulting prompt still exceeds the configured context budget, the selected set
is reduced further while preserving a deterministic first/last subset. Omitted
block identifiers are reported to the model.

\paragraph{Circuit-prefix traces.}
For each selected block, the circuit prefix ending at that block is executed to
construct intermediate behavioral evidence. The model receives a compressed
representation rather than the complete stored trace. For each block, the
representation contains its operation-index range and operation kinds, the most
probable exit basis state and probability, omitted probability mass, the
largest probability change across the boundary with an optional phase change,
and at most one statevector amplitude when statevector extraction is available.

The serialized trace begins with the following header:

\begin{verbatim}
Block operation_range is inclusive; operation text is in the source
program. Snapshot keys: l=operation limit; p=top [basis,probability];
po=omitted probability mass; sv=top [basis,real,imag]. Change entries
are [basis, probability delta, phase delta degrees].
\end{verbatim}

Each selected block is then represented as a compact JSON object. For example:

\begin{verbatim}
{"block_id":"BLOCK-000","block_index":0,
"exit_snapshot":{"l":1,"p":[["00",1.0]],"po":0.0,
"sv":[["00",1.0,0.0]]},
"largest_probability_changes":[["00",0.0,null]],
"operation_kinds":["unitary"],"operation_range":[0,0],
"trace_status":"complete"}
\end{verbatim}

The JSON serialization uses sorted keys and compact separators. The trace ends
with either

\begin{verbatim}
No blocks were omitted.
\end{verbatim}

or a list of omitted middle blocks. In the evaluated implementation, this
omission note is also inserted separately into the judgment template and is
therefore present twice in the final judgment prompt.

\paragraph{Judgment call.}
The initial conversation contains a system instruction identifying the model as
an expert quantum programming assistant, followed by the task specification,
framework requirements, and faulty source program. The judgment call appends
the binary result of the private evaluator and the selected circuit-prefix
trace. Its user prompt is:

\begin{verbatim}
The quantum program above fails evaluation against the specification.
Inspect every supplied quantum block in order and decide whether its
sampled transition is consistent with the intended behavior.

Evaluation feedback:
{final_evaluation_feedback}

Selected block trace:
{selected_block_trace}

{trace_limit_note}

Quantum snapshot caveat:
{quantum_snapshot_caveat}

Examples:
{"block":"BLOCK-000","correct":true,
"explanation":"The sampled transition agrees with the intended
operation behavior."}
{"block":"BLOCK-001","correct":false,
"explanation":"The sampled transition contradicts the intended
behavior; this block should be inspected for the faulty operation."}

Output only the verdict JSON--do not include analysis, Markdown, or
program code. Return one JSON object per supplied block, in supplied
order. Each object must contain `block`, boolean `correct`, and a
short non-empty `explanation`. An array of these objects is also
accepted.
\end{verbatim}

The evaluation-feedback field contains only one of:

\begin{verbatim}
The code is correct.
\end{verbatim}

or

\begin{verbatim}
The code is incorrect.
\end{verbatim}

An initially correct candidate bypasses the debugging loop, so ordinary LDB
judgment iterations receive the latter.

When statevector information is available, the judgment prompt additionally
states that complex amplitudes and relative phases may be used to reason about
probability magnitudes, phase relationships, and entanglement. When only sampled
probabilities are available, it warns that phase errors may remain unobservable
until a later interference operation.

The model must return one verdict for every supplied block. Each verdict
contains the block identifier, a Boolean correctness judgment, and a non-empty
natural-language explanation.

\paragraph{Repair call.}
The complete raw judgment response is retained as an assistant message, so the
repair call receives both the block-level correctness decisions and their
explanations. The subsequent repair instruction is:

\begin{verbatim}
Please fix the {framework_name} code. Return the complete program in
one Markdown code block, using `python` for Python frameworks or
`openqasm3` for OpenQASM.
\end{verbatim}

Thus, the repair stage regenerates the complete program rather than editing
individual blocks.

\paragraph{Iteration, history, and stopping.}
The evaluated implementation permits five debugging iterations. Each normal
iteration consists of one block-judgment call followed by one complete-program
repair call. Only the immediately preceding completed iteration is retained in
ordinary debugging history; earlier judgment and repair exchanges are removed.

After each repaired candidate is produced, the shared private evaluator
determines whether another debugging iteration is required. The model does not
receive the clean reference distribution, the numerical divergence value, or
the candidate distribution. It receives only the binary correct/incorrect
feedback described above, except when profiling fails, as described below.

If the judgment output is malformed or incomplete, the implementation falls back
to the direct whole-program repair described below; no additional format-repair
call is performed. If the iteration limit is reached without a
passing candidate, the last evaluable repaired program is returned rather than
the candidate with the lowest divergence.

\paragraph{Profiling failure.}
If quantum block profiling or trace construction fails, the implementation
falls back to direct whole-program repair. This fallback is an engineering
extension and is not part of the original LDB procedure. The following message
is appended:

\begin{verbatim}
Runtime block profiling was unavailable for the current candidate
({error_type}): {error_message}. Repair the complete program directly
from the task specification.
\end{verbatim}

It is immediately followed by the standard complete-program repair instruction
shown above. No block judgment is performed in this fallback path.

\paragraph{Relation to the original LDB method.}
Table~\ref{tab:ldb_adaptation} summarizes the material differences between the
original LDB procedure and our quantum adaptation.

\begin{table}[h]
\centering
\small
\caption{Principal differences between LDB and its quantum adaptation.}
\label{tab:ldb_adaptation}
\begin{tabular}{p{0.28\linewidth}p{0.62\linewidth}}
\toprule
\textbf{Original LDB} & \textbf{Quantum adaptation} \\
\midrule
CFG-derived executed basic blocks
&
Ordered partitions of constructed quantum operations.
\\

Concrete values of in-scope classical variables
&
Circuit-prefix measurement summaries and compressed state information.
\\

Failed visible unit test provides debugging stimulus
&
A private behavioral evaluator supplies only a binary correctness verdict.
\\

Visible tests determine continuation
&
The shared quantum evaluator determines continuation after each repair.
\\

Python program execution
&
Qiskit, Cirq, PennyLane, and OpenQASM quantum programs.
\\

Up to ten debugging iterations
&
Five debugging iterations in the evaluated implementation.
\\
\bottomrule
\end{tabular}
\end{table}

\subsection{RING Adaptation}
\label{app:ring}

RING~\citep{ring} is included as a representative example-based program repair
baseline. The original method was designed for general-purpose programming
languages and performs repair through three main components: diagnostic-based
localization, few-shot repair generation, and candidate ranking. We implement a
quantum adaptation of RING that preserves these core mechanisms while replacing
the original programming domains with quantum programs.

The adaptation should therefore be viewed as a controlled transfer of RING to
quantum debugging rather than an exact reproduction of the original system.
The goal is to evaluate how a general-purpose repair strategy performs when
applied to quantum programs without providing it with quantum-specific
reasoning capabilities.

Unlike QuRepair, the adapted RING baseline does
not receive quantum semantic evidence. In particular, it does not use circuit
representations, framework-specific semantic rules, API documentation evidence,
execution feedback, mutation metadata, mutation locations, or reference
behavior during generation. Its input consists only of the faulty source
program, available language-tool diagnostics, and retrieved buggy/fixed repair
examples.

\textbf{Repair Workflow.} The adapted RING method follows the original one-shot repair formulation.
Given a faulty quantum program, it performs the following steps:

\begin{enumerate}[leftmargin=*]
    \item obtain available parser or importer diagnostics;
    \item retrieve similar buggy/fixed quantum repair examples;
    \item generate multiple repair candidates using few-shot prompting;
    \item rank candidates using model likelihood;
    \item evaluate the three highest-ranked candidates using the shared quantum
    behavioral evaluator.
\end{enumerate}

As in the original RING formulation, evaluation results are not returned to the
model and no iterative repair-feedback loop is performed. Each repair attempt
is therefore independent of the evaluator outcome.

\textbf{Diagnostic-Based Localization.}
RING does not perform a separate learned fault-localization stage. Instead,
localization information is obtained from available language tooling and
provided directly to the repair prompt.

For Python-based quantum frameworks (Qiskit, Cirq, and PennyLane), the source
program is first processed using Python's abstract syntax tree parser. When
parsing fails, the resulting diagnostic message and source location are
included:

\begin{verbatim}
Error: <parser message>.
Error in line: <line>, span starts <start> and ends <end>.
\end{verbatim}

For OpenQASM programs, the implementation uses the Qiskit OpenQASM importer.
Importer failures are converted into diagnostics supplied to the model.

When no parser or importer diagnostic is produced, RING receives no explicit
localization information. Consequently, API misuse, runtime failures, and
quantum-semantic faults are not localized by this stage. The baseline is not
provided with mutation locations, execution traces, failing assertions, or
reference probability distributions.

\textbf{Few-Shot Example Retrieval.} Following RING, repair generation is guided by buggy/fixed demonstrations. The
adapted example database contains framework-specific quantum repair examples
for Qiskit, Cirq, PennyLane, and OpenQASM. Each example contains a faulty
program, its diagnostic when available, and the corresponding repaired program.

When a diagnostic is available, examples are selected using diagnostic-message
similarity. Diagnostic texts are embedded using the pretrained
\texttt{microsoft/codebert-base}  \citep{feng2020codebert}. The final hidden representations are
mean-pooled over non-padding tokens and L2-normalized. Candidate examples are
then ranked using cosine similarity between the target diagnostic and each
example diagnostic.

The evaluated configuration uses three few-shot demonstrations. Examples
corresponding to the same task identifier as the target, as well as identical
faulty/fixed pairs, are excluded during selection.

If the target program has no diagnostic, diagnostic-based retrieval cannot be
performed. In this case, the implementation falls back to three fixed
framework-specific demonstrations.

\textbf{Prompt Construction.} The repair prompt follows RING's completion-style formulation. Each retrieved
demonstration is represented as:

\begin{verbatim}
### Buggy <framework>
<buggy program>
<diagnostic>

### Fixed <framework>
<fixed program>
\end{verbatim}

Each demonstration also starts with a one-line task instruction, for example
``Repair the Qiskit program. Return the corrected complete source code.''
The faulty target program is appended after the demonstrations. The prompt does
not include the clean reference program, mutation type, mutation location,
execution result, expected probability distribution, or evaluator feedback.

Therefore, unlike QuRepair, RING must infer repairs
primarily from the faulty source code, available diagnostics, and retrieved
examples.

\textbf{Candidate Generation and Ranking.} The adapted implementation generates ten candidate repairs from a single
prompt. Sampling uses temperature $0.7$ and $\texttt{top\_p}=1.0$. Candidate
outputs are ranked using the average log-probability of generated tokens,
following the ranking mechanism used by RING.

For a generated candidate containing tokens
$y_1,\ldots,y_n$, the ranking score is:

\[
s(y)=
\frac{1}{n}
\sum_{i=1}^{n}
\log p(y_i \mid y_{<i},x),
\]

where $x$ denotes the repair prompt. Candidates with higher scores are ranked
first. Duplicate candidates and candidates identical to the faulty program are
removed before ranking.

The original RING evaluation considers multiple ranked candidates rather than
only the highest-ranked completion. Following this evaluation philosophy, our
implementation evaluates the three highest-ranked unique candidates after
generation. The ranking mechanism is therefore preserved, while correctness is
determined using the quantum behavioral evaluator described below.

\textbf{Evaluation.} RING does not use execution feedback during generation. After ranking, the
three highest-ranked unique candidates are evaluated independently using the
shared quantum behavioral evaluator described in
Appendix~\ref{app:evaluator}.

Repair success is measured using a Top@3 criterion: an instance is considered
successfully repaired if at least one of the three evaluated candidates passes
the evaluator. Successful lower-ranked candidates are not used to update the
prompt or influence subsequent generations.

The original RING evaluation relied on language-specific correctness criteria.
In contrast, our evaluation measures quantum behavioral equivalence. A
candidate repair is successful only if it executes successfully and produces a
probability distribution whose KL divergence from the reference behavior is
below the predefined threshold.

\textbf{Differences from Original RING}

Table~\ref{tab:ring_adaptation} summarizes the main changes introduced by the
quantum adaptation.
\begin{table}[h]
\centering
\small
\caption{Principal implementation differences between RING and the quantum adaptation.}
\label{tab:ring_adaptation}
\begin{tabular}{p{0.32\linewidth}p{0.55\linewidth}}
\toprule
\textbf{Original RING} & \textbf{Quantum adaptation} \\
\midrule

Compiler, parser, static analyzer, and linter diagnostics
&
Parser/importer diagnostics only when available; no quantum semantic diagnostics
\\

Diagnostic-driven smart example selection evaluated through benchmark leave-one-out construction
&
CodeBERT diagnostic retrieval when diagnostics exist, otherwise fixed demonstrations
\\

Generation evaluated using language-specific correctness criteria and edit constraints
&
Repair correctness determined by a quantum behavioral evaluator without an edit-distance constraint
\\

Candidate evaluation reported at pass@1, pass@3, and pass@50
&
Ten generated candidates with Top@3 evaluation
\\

Post-generation localization analysis of repaired edits
&
No localization accuracy measurement
\\

Completion-style Codex generation
&
Chat-based generation requiring code extraction from model responses
\\

\bottomrule
\end{tabular}
\end{table}

\subsection{NL-Debugging}
\label{app:nl_debugging}

\paragraph{Adaptation.}
We implement a quantum adaptation of
NL-Debugging~\citep{nldebugging}. The central idea of NL-Debugging is to
perform repair through a natural-language intermediate representation rather
than modifying the faulty program directly. The method first backtranslates
the current program into a high-level natural-language sketch, analyzes the
observed failure, refines the sketch in natural-language space, and finally
regenerates executable code from the corrected sketch.

Our implementation preserves this backtranslation--refinement--regeneration
structure while adapting the prompts, execution feedback, and regeneration
requirements to quantum programs. The method is iterative: a regenerated
candidate is evaluated and, if it remains incorrect, becomes the current
program for the following debugging iteration.

\paragraph{Interaction sequence.}
Before debugging begins, the current program is evaluated using the common
evaluator described in Appendix~\ref{app:evaluator}. If the program already
passes evaluation, it is returned immediately. Otherwise, each debugging
iteration consists of four model calls:

\begin{enumerate}
    \item backtranslation of the current program into a natural-language
    sketch
    \item analysis of the failure and its likely root cause
    \item refinement of the natural-language sketch using that analysis
    \item regeneration of a complete executable program from the refined
    sketch.
\end{enumerate}

The regenerated program is then evaluated. If it passes, debugging terminates.
Otherwise, it becomes the current candidate for the next iteration.

The evaluated configuration uses
\texttt{continuous=False}. Consequently, the natural-language representation
is not simply carried forward as the sole representation of the program.
Instead, after an unsuccessful repair, the newly generated source program is
backtranslated again at the beginning of the following iteration. This
maintains the code-to-natural-language-to-code cycle used by NL-Debugging.

\paragraph{Backtranslation.}
The first model call converts the current quantum program into a high-level
natural-language representation. The implementation uses the \emph{Sketch}
representation from NL-Debugging rather than the alternative pseudocode or
key-point representations investigated in the original paper.

The principal instruction is:

\begin{quote}
\texttt{Translate the supplied quantum program into a precise
natural-language sketch of its intended algorithmic operations.}
\end{quote}

The model receives the task specification together with the current source
program. The purpose of this stage is to represent the program's algorithmic
and quantum behavior in natural language, allowing subsequent debugging to
operate on its higher-level logic rather than directly on source-code syntax.

For a quantum program, the sketch may therefore describe, for example, state
preparation, gate applications, control and target relationships, parameterized
rotations, entangling operations, measurements, and the intended flow of the
constructed circuit.

The backtranslation stage does not itself modify the source program.

\paragraph{Execution feedback.}
After evaluation, the implementation constructs a compact description of the
observed outcome for use during natural-language debugging. The feedback
interface supports the following failure classes:

\begin{verbatim}
syntax_error
invalid_output
execution_error
distribution_mismatch
unknown_failure
\end{verbatim}

The available evaluator information is converted into this representation
before being supplied to the analysis and refinement stages. The clean
reference implementation is never exposed to the model.

This differs in representation from the original NL-Debugging setting. The
original method executes the current program against visible test cases and
constructs feedback from the test input, expected output, and observed
execution output. Our adaptation instead communicates evaluator-compatible
feedback suitable for quantum programs, for which correctness may depend on
program execution, circuit behavior, or output distributions rather than a
single deterministic classical output.

\paragraph{Failure analysis.}
The second model call performs explicit root-cause analysis. Its inputs include
the task specification, current source program, generated natural-language
sketch, and available execution feedback.

The model is instructed to provide a short explanation of why the current
program failed. The response is restricted to approximately two or three
sentences and must identify the root cause without providing code, a corrected
program, or explicit repair instructions.

Conceptually, the analysis stage computes

\[
    A_t =
    f_{\mathrm{LLM}}
    \left(
        S,\,
        C_t,\,
        N_t,\,
        F_t
    \right),
\]

where \(S\) is the task specification, \(C_t\) is the program at iteration
\(t\), \(N_t\) is its backtranslated natural-language sketch, and \(F_t\)
denotes the available execution feedback.

This stage provides an explicit reasoning step between observing a failure and
modifying the natural-language representation. It is therefore not a formal
statistical or spectrum-based fault-localization procedure. Instead,
localization is implicit: the model infers the likely erroneous component or
assumption from the program, its natural-language representation, the task
specification, and the available execution evidence.

\paragraph{Natural-language refinement.}
The third model call modifies the natural-language representation rather than
the program itself. The model receives the original sketch, source program,
task specification, execution feedback, and the root-cause analysis generated
in the preceding stage.

It is instructed to produce a corrected natural-language sketch that addresses
the identified failure. No executable code is requested at this stage. Thus,
if the backtranslation is denoted by \(N_t\) and the analysis by \(A_t\), the
refinement stage produces

\[
    N_t^{\prime}
    =
    f_{\mathrm{LLM}}
    \left(
        S,\,
        C_t,\,
        N_t,\,
        F_t,\,
        A_t
    \right).
\]

The intent is to move the repair operation into natural-language space.
Rather than asking the model to locally edit individual source-code tokens, the
model can revise the higher-level description of how the program should
operate. This may involve changing an incorrect algorithmic assumption,
reordering operations, correcting a control/target relationship, revising a
measurement strategy, or otherwise altering the description from which the
next implementation will be generated.

The original NL-Debugging method similarly separates analysis from refinement:
the model first reasons about the cause of the observed failure and then uses
that analysis to construct a corrected natural-language sketch.

\paragraph{Code regeneration.}
The final model call translates the refined sketch back into executable
quantum code. The regeneration prompt contains the task specification, refined
natural-language representation, target framework, and the execution
requirements imposed by the common experimental interface.

The model must return one complete program in a single Markdown code block.
Python-based frameworks use a \texttt{python} fence, whereas OpenQASM uses an
OpenQASM-compatible fence. Explanatory prose and multiple alternative
implementations are not accepted.

The resulting candidate can be represented as

\[
    C_{t+1}
    =
    f_{\mathrm{LLM}}
    \left(
        S,\,
        N_t^{\prime},\,
        R
    \right),
\]

where \(R\) denotes the framework and execution-interface requirements.

The regeneration stage therefore produces the complete program rather than a
localized patch. This is consistent with the original NL-Debugging formulation,
in which executable code is regenerated from the corrected natural-language
representation.

\paragraph{Candidate extraction.}
The regeneration response must contain an extractable complete program.
For Qiskit, Cirq, and PennyLane, the implementation expects a Python-compatible
fenced code block. For OpenQASM, it expects an OpenQASM-compatible fenced
block.

The extracted program is normalized and passed to the common evaluator.
Failure to obtain a valid program from the regeneration response terminates
the method with a pipeline error; no additional format-repair call is made.

Unlike Self-Debugging and LDB, the four stages of an NL-Debugging iteration
are issued as separate model requests rather than being maintained as a
single growing conversation. Information from an earlier stage is explicitly
inserted into the prompt for the subsequent stage.

\paragraph{Iteration and stopping.}
The evaluated implementation permits a maximum of five debugging iterations.
Each complete unsuccessful iteration normally requires four model calls: one
for backtranslation, one for root-cause analysis, one for natural-language
refinement, and one for code regeneration. A task that exhausts all five
iterations can therefore require up to twenty debugging-time model calls.

The generation temperature is fixed to \(0\), and one output is requested from
each stage.

After every regeneration, the resulting program is evaluated. The loop
terminates when the candidate passes evaluation, when one of the model stages
fails to satisfy its output protocol, or when the five-iteration limit is
reached. Evaluator feedback therefore determines whether another
backtranslation--refinement--regeneration cycle is required.

\paragraph{Natural-language representation.}
The original NL-Debugging study investigates several possible intermediate
representations, including pseudocode, key points, and natural-language
sketches. Our implementation uses only the Sketch representation.

The sketch representation is intentionally more descriptive than a compact
list of key points while remaining more abstract than executable code. Its
purpose is to expose the program's overall reasoning and algorithmic structure
so that a logical error can be revised without constraining the model to a
small source-level modification.

No explicit search over alternative natural-language representations is
performed during our experiments. Similarly, each stage generates a single
representation rather than sampling multiple natural-language candidates and
selecting among them.

\paragraph{Evaluator interaction.}
Execution feedback is used during the iterative debugging process, but the
model does not receive the clean reference implementation or direct access to
the evaluator itself. Only the feedback representation constructed by the
method is inserted into subsequent analysis and refinement prompts.

The evaluator is invoked after the original candidate and after regenerated
candidates to determine whether debugging should continue. A candidate is
considered experimentally repaired only according to the common evaluator;
the model's natural-language analysis or refined sketch does not independently
determine correctness.

\paragraph{Relation to the original NL-Debugging method.}
The adaptation preserves the defining mechanism of
NL-Debugging~\citep{nldebugging}: transforming faulty code into natural
language, analyzing execution feedback in conjunction with that
representation, correcting the program logic in natural-language space, and
regenerating executable code from the refined representation. It also retains
the Sketch representation used as the default configuration in the original
method, temperature \(0\), iterative execution-guided repair, and a maximum
of five debugging iterations.

The principal differences arise from adapting the method from classical
algorithmic programming tasks to quantum programs. The original experiments
obtain detailed
visible-test feedback containing the input, expected output, and current
program output. Our implementation  converts the feedback available from the common quantum
evaluator into a smaller set of execution-status categories.

The original study also evaluates multiple intermediate natural-language
representations and analyzes their effects on debugging performance. Our
implementation fixes the representation to Sketch and does not reproduce the
paper's pseudocode, key-point, natural-language sampling, diversity, or
long-chain-of-thought experiments.

\subsection{QBugLM Adaptation}
\label{app:qbuglm}

\paragraph{Adaptation.}
We implement a quantum debugging method adapted from QBugLM rather than a
direct reproduction of the original system. The adaptation preserves the
Finder--Fixer decomposition and simulation-based validation workflow while
modifying the surrounding evaluation setting to enable controlled comparison
with other debugging methods.

The original QBugLM workflow consists of four conceptual stages:
\begin{enumerate}[leftmargin=*]
\item \textbf{QBugGen} generates or injects faulty quantum programs.
\item \textbf{QBugFind} localizes and classifies the suspected fault.
\item \textbf{QBugFix} generates a corrected candidate program.
\item \textbf{QBugCheck} validates the candidate and determines whether
further debugging is required.
\end{enumerate}

In our evaluation, QBugGen is not executed because faulty programs are generated
before debugging through the shared benchmark construction procedure. Instead,
each method receives the same pre-generated faulty instance, framework-specific
execution interface, and hidden behavioral oracle. QBugFind and QBugFix are retained as the localization and repair stages. The validation role of QBugCheck is kept but implemented by the shared evaluator. No stage receives access to the clean program, mutation
metadata, reference distribution, numerical evaluator scores, or other
method-specific information unavailable to competing approaches.

Unlike the original OpenQASM-oriented setting, our implementation extends QBugLM
to Qiskit, Cirq, PennyLane, and OpenQASM. QBugCheck is also replaced with the
shared behavioral evaluator used throughout the experiments, which determines
correctness using the output-distribution criterion described in
Appendix~\ref{app:evaluator}.

\paragraph{QBugFind.}
QBugFind is implemented as a tool-using language-model agent that performs fault
localization and classification. It receives the task specification, current
faulty program, framework requirements, attempt number, and abbreviated
information from previous failed attempts. It does not receive simulator
execution traces, runtime exceptions, the reference distribution, KL-divergence
values, clean source code, or mutation metadata.

The Finder is instructed to produce a structured report containing:
\begin{verbatim}
BUG_LINE: <line number(s)>
BUG_TYPE:
MUTATED:
REASON:
\end{verbatim}

The returned bug categories are normalized into four groups:
\begin{verbatim}
deprecated_syntax
structural_error
gate_overuse_misuse
semantic_deviation
\end{verbatim}

Alternative model-generated labels are mapped into these categories before
being passed to the repair stage. Malformed reports are handled according to the
failure procedure described below.

\paragraph{QBugFix.}
QBugFix receives the Finder report, task specification, framework requirements,
current faulty program, previous attempt history, and restricted file tools. It
is instructed to produce a minimal repair while preserving the intended
algorithmic behavior. The Fixer writes exactly one complete candidate program to
the designated output file; code returned only in the conversational response
is not considered an executable candidate.

\paragraph{QBugCheck.}
Candidates that satisfy syntax and framework-shape validation are evaluated by
the shared quantum evaluator. The evaluator executes the candidate and compares
its output distribution with the reference distribution using the KL-divergence
criterion described in Appendix~\ref{app:evaluator}. The model receives only a
binary correctness outcome and never observes numerical evaluation feedback.

\paragraph{Iteration and configuration.}
The repair loop allows up to five attempts. Each attempt follows the sequence:
QBugFind, QBugFix, structural validation, and behavioral evaluation. Previous
attempts are summarized through retry history, while detailed evaluator
information remains private. The evaluated configuration uses
\texttt{openai/gpt-4o} with temperature 0.0 and the same model configuration
used for the other baseline methods.

\paragraph{Relation to the original QBugLM method.}
The original QBugLM framework combines QBugGen, QBugFind, QBugFix, and QBugCheck
in an OpenQASM-centered debugging environment. Our implementation retains the
core Finder--Fixer decomposition but changes the experimental setting in three
ways: faulty programs are generated externally rather than by QBugGen, QBugCheck is replaced by the shared distributional behavioral
criterion used for all methods, and the workflow is extended from OpenQASM to all four frameworks. These modifications ensure that QBugLM is
compared under the same benchmark, oracle, and correctness standard as the
remaining debugging methods while preserving its original localization and
repair structure.

\section{Program Selection}
\label{app:programs}

The controlled benchmark is built from parameterized quantum-program factories
rather than from isolated hand-written snippets. The source suite contains 36
configured MQT-derived program families before final retention. After applying
the framework-specific construction and validation requirements described in
the main paper, the retained corpus contains 34 benchmark families and 136
clean framework-specific program instances.

The frozen \emph{non-API} mutation run records 541 accepted mutation groups.
Each accepted group has one retained faulty artifact for Qiskit, Cirq,
PennyLane, and OpenQASM, yielding 2,164 framework-specific non-API faulty
artifacts. API misuse is generated and validated through a separate locked
cross-framework catalog described in Appendix~\ref{app:bugs}; API groups are
therefore not included in the 541/2,164 non-API counts.

\paragraph{Primary evaluation subset selection.}
The primary controlled evaluation uses a fixed subset of 152 benchmark tasks selected from the validated benchmark pool before running any of the debugging methods; repair outcomes or model performance therefore did not influence task inclusion. From the validated mutants, we selected tasks to provide coverage across the available algorithm families and fault families while keeping the evaluation computationally tractable and limiting the substantial inference and execution costs associated with evaluating multiple debugging methods across four target frameworks. Selection was performed at the logical task level rather than independently for each target framework, so each selected task was evaluated using its corresponding Qiskit, Cirq, PennyLane, and OpenQASM implementation. This preserves a matched cross-framework design in which the same task composition is used for every framework, avoiding confounding framework comparisons with differences in the evaluated tasks. The resulting subset contains 105 local, 25 quantum-semantic, and 22 API tasks, its distribution across algorithm families is reported below.

\begin{table}[ht]
\centering
\begin{tabular}{lrrrr}
\hline
Algorithm & Local & Semantic & API & Total \\
\hline
ae                       &  6 &  0 & 0 &  6 \\
bmw quark cardinality   &  9 &  1 & 0 & 10 \\
bmw quark copula        & 10 &  2 & 2 & 14 \\
bv                       & 10 &  3 & 0 & 13 \\
dj                       &  7 &  0 & 0 &  7 \\
draper qft adder        &  1 &  0 & 1 &  2 \\
dynamic qft             &  3 &  1 & 1 &  5 \\
ghz                      &  6 &  0 & 2 &  8 \\
ghz dynamic             &  3 &  0 & 0 &  3 \\
grover                   &  6 &  0 & 0 &  6 \\
hhl                      &  2 &  0 & 2 &  4 \\
iqpe                     &  5 &  1 & 3 &  9 \\
qaoa                     &  6 &  0 & 0 &  6 \\
qft                      &  0 &  1 & 0 &  1 \\
qftentangled             &  6 &  0 & 2 &  8 \\
qpeexact                 &  4 &  1 & 2 &  7 \\
qpeinexact               &  3 &  2 & 2 &  7 \\
qwalk                    &  6 &  0 & 1 &  7 \\
rg qft multiplier       &  1 &  0 & 0 &  1 \\
seven qubit steane code & 4 & 12 & 3 & 19 \\
wstate                   &  7 &  1 & 1 &  9 \\
\hline
Total                    & 105 & 25 & 22 & 152 \\
\hline
\end{tabular}
\caption{Distribution of the 152 mutant tasks by algorithm and source.}
\end{table}

\paragraph{Core algorithmic programs.}
The 36 configured families are Amplitude Estimation (AE), BMW Quark
cardinality and copula variants, Bernstein--Vazirani, Deutsch--Jozsa, GHZ,
Dynamic GHZ, Graph State, Grover, HHL, iterative QPE, QAOA, QFT, Dynamic
QFT, entangled QFT, QNN, exact and inexact QPE, Quantum Walk, W-State, CDKM
ripple-carry adder, Draper QFT adder, full adder, half adder, modular adder,
multiplier, HRS cumulative multiplier, RG QFT multiplier, VBE ripple-carry
adder, the seven-qubit Steane code, Shor's nine-qubit code, Shor's algorithm,
VQE with RealAmplitudes, VQE with EfficientSU2, VQE with TwoLocal, and Random
Circuit.

\paragraph{Retained program inventory.}
The frozen run retains all configured families except Random Circuit and
Shor's algorithm, yielding 34 retained families and 136 clean
framework-specific program instances. The frozen non-API mutation run
contains 541 accepted mutation groups and 2,164 framework-specific faulty
artifacts, while the primary controlled experiments use the selected
152-task subset.

Several factories are parameterized, so assigning one universal qubit count or
circuit size to an algorithm name would be misleading. The final benchmark
manifest records these values per instantiated program rather than in a
hand-maintained paper table.

\subsection{Cross-Framework Construction}

Qiskit is used as the canonical source representation for benchmark generation.
Cirq and PennyLane targets are generated as native standalone programs and do
not import Qiskit at runtime. OpenQASM targets are likewise emitted as
standalone OpenQASM programs under the same intended computation and observable
contract. The translation process preserves natural source structure where it
can be represented faithfully, including function arguments, loops, formulas,
and algorithm-local helper functions for the Python frameworks. Compatibility
helpers that only reimplement Qiskit behavior are removed when a native target
operation exists; when an exact high-level analogue does not exist, the
configured Qiskit construct is lowered during generation and emitted as native
target operations.

The current translation environment pins Qiskit~2.3.0, Cirq~1.7.0, and
PennyLane~0.45.1. Clean targets must parse or import, construct the expected
quantum object, execute under the target framework, and satisfy semantic
equivalence checks before corresponding non-API mutants are admitted to the
benchmark.

\subsection{Measurement Contract and Exclusion}

Each program carries an explicit observable mapping that defines the logical
classical output used by the evaluator. Terminal all-qubit measurements,
partial measurement, reordered classical destinations, and supported dynamic
measurement behavior are normalized through this mapping rather than inferred
from raw count-string order.

A configured program is excluded when it cannot be represented faithfully in a
target framework, cannot be executed under the common interface, or lacks a
reliable semantic oracle. Unsupported translation is recorded explicitly as its
own status rather than merged into generic execution failure. The final
retained-program list and all exclusions are generated from the frozen
benchmark manifest.

\section{Bug Taxonomy and Injection Procedure}
\label{app:bugs}

The mutation system is deterministic. For non-API faults, candidate source
sites are enumerated from the canonical Qiskit program and each mutation applies
a fixed source transformation. The method records the source program hash,
operator name, selected location, variant, and operator-specific metadata. The
global experiment seed is used where sampled validation requires randomness;
it is not used to randomly choose the source mutation itself. An attempted
mutation returns an explicit outcome such as success, not applicable,
unsupported, or error.

The selected fault families are informed by empirical studies of quantum
software faults~\citep{IdentifyingBugPatterns}. The implementation uses two
distinct injection paths: canonical-source injection for non-API local and
quantum-semantic faults, and a locked target-level catalog for API misuse.

\subsection{Local Source and Operation Mutations}

The local family contains conventional source mutations that perturb one
operation, operand, parameter, or measurement without requiring
algorithm-level structural recognition:

\begin{description}[leftmargin=3.5cm,style=nextline]
    \item[\texttt{GATE\_DELETE}] Remove one applicable quantum-operation
    statement.
    \item[\texttt{GATE\_INSERT}] Insert a deterministic compatible quantum
    operation at an applicable source location.
    \item[\texttt{GATE\_REPLACE}] Replace one supported operation by a
    different gate family according to the fixed replacement rules.
    \item[\texttt{GATE\_DUPLICATE}] Duplicate one selected quantum-operation
    statement.
    \item[\texttt{OPERAND\_SWAP}] Exchange operands of an applicable
    multi-qubit operation.
    \item[\texttt{QUBIT\_REPLACE}] Replace one operand by another valid qubit
    or wire expression.
    \item[\texttt{PARAMETER\_MUTATE}] For an ordinary numeric gate parameter,
    add $\pi/4$. For recognized library-circuit construction, mutate a saved
    configuration parameter by replacing an explicit \texttt{entanglement}
    setting with \texttt{"linear"} when available, or otherwise increasing the
    configured \texttt{reps}/depth parameter by one.
    \item[\texttt{MEASURE\_DELETE}] Remove one measurement statement.
    \item[\texttt{MEASURE\_INSERT}] Insert before an eligible operation an
    additional measurement using an already existing measurement's quantum and
    classical targets in the same source scope.
    \item[\texttt{MEASURE\_TARGET}] Corrupt the qubit-to-classical-destination
    mapping of one measurement.
    \item[\texttt{XGATE}] Replace a programmer-owned gate call by a fixed,
    distinct wrong gate-family mapping.
\end{description}

The implementation classifies \texttt{OPERAND\_SWAP},
\texttt{PARAMETER\_MUTATE}, and \texttt{MEASURE\_INSERT} as local mutations.

\subsection{API Misuse Mutations}

API misuse is generated separately because Qiskit, Cirq, PennyLane, and
OpenQASM do not share one source-level API representation. The locked catalog
contains 51 logical API-misuse groups: 35 \texttt{API\_WRONG\_ARITY} groups,
11 \texttt{API\_WRONG\_NAME} groups, and 5
\texttt{API\_WRONG\_CONDITIONAL} groups. Each logical group contains one
framework-specific mutation specification for each of the four target
frameworks.

\begin{description}[leftmargin=4.5cm,style=nextline]
    \item[\texttt{API\_WRONG\_ARITY}] Change the operand or argument count of a
    selected framework/gate call so that the mutated target fails with an
    attributable arity, operand, wire, or qubit error.
    \item[\texttt{API\_WRONG\_NAME}] Replace a selected operation/API name with
    a catalogued nonexistent or invalid name.
    \item[\texttt{API\_WRONG\_CONDITIONAL}] Replace or misuse a
    framework-specific conditional-control API so that the failure is
    attributable to the injected conditional API operation.
\end{description}

An API group is accepted only when the corresponding clean target succeeds and
the mutated target fails for the intended API-related reason. The validator
rejects failures at unrelated stages and checks compatibility between the
observed failure category and the catalogued mutation.

\subsection{Quantum-Semantic Mutations}

The structure-aware family encodes recurring quantum-programming failure
mechanisms. These mutations are applied only when their structural precondition
is detected.

\begin{description}[leftmargin=2.8cm,style=nextline]
    \item[\texttt{QORDER}] Reverse one explicit operation interface, such as a
    qubit list supplied to \texttt{append} or \texttt{compose}, so that qubit
    ordering is coherently wrong at that logical boundary.
    \item[\texttt{PERM}] Corrupt an observable or measurement permutation while
    leaving the preceding computation unchanged.
    \item[\texttt{RESET}] Remove a reset only from a detected
    measurement--reset--reuse sequence.
    \item[\texttt{XBASIS}] Remove the basis conversion immediately preceding a
    supported non-$Z$-basis measurement pattern.
    \item[\texttt{VRZ}] Remove or corrupt a phase rotation whose effect becomes
    observable after a later basis transformation and measurement.
    \item[\texttt{QFT}] Corrupt a recognizable QFT/inverse-QFT use, for example
    by toggling supported QFT configuration such as inverse/swap behavior or by
    inverting the call at a recognized composition site.
    \item[\texttt{UNCOMP}] Remove or disrupt a recognizable inverse cleanup or
    uncomputation region when the required pattern is present.
    \item[\texttt{DECOMP}] Swap adjacent source operations that share a qubit
    and are shown by the bounded validation check to be noncommuting. The stored
    identifier is retained for compatibility, but the implemented fault is an
    operation-order corruption rather than replacement of a composite gate's
    internal decomposition.
    \item[\texttt{SP}] Misuse an explicitly recognizable state-preparation
    operation at its call site when the source pattern is present.
    \item[\texttt{VQEM}] Remove an explicitly identifiable mitigation,
    twirling, folding, or related operation when present.
    \item[\texttt{GPHASE}] Insert a phase of $\pi/4$ on the control operand
    immediately after a supported controlled operation, making the resulting
    relative phase observable under later interference/control.
    \item[\texttt{MAPINFO}] Remove explicit mapping metadata at a supported
    adapter or transpilation call when such metadata is source-owned.
    \item[\texttt{MATRIX}] Conjugate an explicitly supplied custom-unitary
    matrix when the source directly implements such a matrix.
\end{description}

Not every catalogued semantic operator is applicable to the retained source
suite. In the frozen 541-group non-API run, no accepted instances were retained
for \texttt{UNCOMP}, \texttt{SP}, \texttt{VQEM}, \texttt{MAPINFO}, or
\texttt{MATRIX}. Their presence above describes supported operator families and
does not imply nonzero representation in the retained run.

\subsection{Retained Non-API Mutation Counts}

The frozen non-API run contains 541 accepted mutation groups, corresponding to
2,164 framework-specific faulty artifacts. The implementation classifies 481 of
these groups as local source/operation mutations and 60 as structure-aware
quantum-semantic mutations.

\begin{table}[h]
\centering
\small
\caption{Accepted mutation groups in the frozen non-API run.}
\label{tab:retained_mutation_counts}
\begin{tabular}{lr@{\hspace{1.2em}}lr}
\toprule
\textbf{Local mutation} & \textbf{Groups} &
\textbf{Quantum-semantic mutation} & \textbf{Groups} \\
\midrule
Gate deletion & 88 & Relative-phase (\texttt{GPHASE}) & 28 \\
Gate replacement & 83 & Qubit ordering (\texttt{QORDER}) & 13 \\
Gate insertion & 73 & Noncommuting order (\texttt{DECOMP}) & 9 \\
X-gate family error & 71 & QFT corruption & 4 \\
Gate duplication & 59 & Basis conversion (\texttt{XBASIS}) & 3 \\
Qubit replacement & 53 & Reset/reuse & 1 \\
Operand swap & 24 & Measurement permutation & 1 \\
Parameter mutation & 18 & Phase rotation (\texttt{VRZ}) & 1 \\
Measurement deletion & 6 & & \\
Measurement insertion & 5 & & \\
Measurement target & 1 & & \\
\midrule
\textbf{Local subtotal} & \textbf{481} &
\textbf{Semantic subtotal} & \textbf{60} \\
\bottomrule
\end{tabular}
\end{table}

\subsection{Cross-Framework Injection Alignment}

For non-API faults, local and structure-aware mutations are source
transformations of the canonical Qiskit program. They are not independently
invented after translation. The mutated canonical program is processed through
the same translation/emission machinery used to generate the framework targets.
For translated Cirq and PennyLane artifacts, provenance metadata links the
changed canonical source region to emitted target operations where available.
OpenQASM is emitted under the same intended computation and observable contract.
A retained group is admitted only when the intended change survives the
cross-framework construction and the target remains evaluable under the
category's validity requirements.

API faults follow the separate target-level catalog described above. This is
necessary because conversion to another representation can remove the original
framework-API evidence. Source-framework API calls are therefore not
approximated by unrelated textual edits after conversion.

\section{Mutation Validation}
\label{app:mutation_validation}

Mutation validation answers three separate questions: whether the intended edit
was produced, whether the resulting artifact satisfies the validity
requirements of its fault category, and, for non-API cross-framework faults,
whether the intended mutation survives translation into the target
representation. These checks are deliberately separated so that a runnable
target is not mistaken for a faithful mutant.

\subsection{Applicability and Source Modification}

Each non-API operator first checks its structural preconditions. An absent
precondition returns a ``not applicable'' result; an unsupported
language/representation or unavailable transformation returns a separate
``unsupported'' result. For a successful mutation, the manifest records the
changed source location or operation indices, original and mutated fragments
where available, the mutation variant, and operator-specific details. The
method verifies that the output differs from the clean canonical source in
the intended region.

API groups use catalogued selectors and expected source snippets to establish
the intended target-level site. The API validator verifies that the mutated
source contains the intended catalogued edit before execution.

\subsection{Parse, Construction, and Execution Requirements}

Validity requirements depend on the category. Non-API semantic mutations
intended to model executable quantum mistakes must parse, construct, and
execute under the required interface. A semantic mutant that fails for an
unrelated parse, construction, or execution reason is rejected rather than
relabeled as a simpler syntax or API bug.

API misuse intentionally follows a different criterion. For every
framework-specific API variant, the corresponding clean target must succeed
under the API validator, while the mutated target must fail at the expected
API/build/import stage for an attributable reason. A mutated target that
succeeds, or fails for an unrelated reason, is rejected.

\subsection{Semantic Difference}

For non-API categories intended to alter observable behavior, the mutant is
compared with the clean reference under the validation oracle. Small supported
circuits can be checked with exact or dense simulation within the configured
validation bound; sampled or measurement-sensitive cases use the same
normalized observable mapping as the experiment. A behaviorally equivalent
mutant is rejected from categories that require semantic difference.

This check is distinct from final debugging evaluation: it validates the
benchmark instance before any LLM sees it.

\subsection{Translation Preservation}

For non-API mutations, cross-framework validation checks both the clean
translation and preservation of the injected change. Provenance checks compare
the changed canonical source region with emitted target operations where
supported, while semantic-equivalence checks verify the corresponding clean
translations. Observable-mapping checks ensure that target measurements are
interpreted using the same logical output ordering as the canonical source.

A target that executes but silently changes the clean algorithm or loses the
intended mutation is rejected. Unsupported exact translation is recorded
explicitly rather than replaced by an approximate runnable program.

\subsection{Recorded Rejection Reasons}

The manifests distinguish at least: not applicable; unsupported operator;
source modification not produced; parse or import failure when execution was
required; construction failure; execution failure; behaviorally equivalent
mutant; clean-target translation mismatch; mutation not preserved in
translation; invalid observable mapping; evaluator failure; clean API target
failure; mutated API target unexpectedly succeeding; and API failure category
not matching the intended injected misuse.

\section{Bugs4Q-Robust Evaluation}
\label{app:bugs4q}

We use Bugs4Q-Robust~\citep{bugs4qrobust} as an external source of real Qiskit
defects for RQ3. These programs are not processed by our mutation operators.
Accordingly, this experiment does not test whether the controlled mutation
categories are realistic; it tests whether the conclusions obtained on the
controlled corpus remain valid for independently collected faults that may
differ in context, complexity, and composition.

\subsection{Selection and Evaluation}

Bugs4Q-Robust contains 37 executable artifacts with buggy programs, corrected
programs, and associated test code~\citep{bugs4qrobust}. We retain the 29 cases
for which the buggy program fails and the corresponding corrected program
passes the official benchmark test in the pinned execution environment. This
criterion follows the fail-to-pass notion of artifact existence used in the
Bugs4Q-Robust reproducibility study, while the original Bugs4Q benchmark
provides tests intended to distinguish buggy and fixed versions
~\citep{bugs4qrobust,bugs4q}. The resulting evaluation set contains 29 Qiskit
tasks:
\[
\{1,2,3,4,5,6,7,8,10,11,12,13,16,17,18,19,20,24,25,26,27,28,29,31,33,37,38,39,42\}.
\]

We exclude IDs 9, 30, 35, and 40 because the buggy program fails but the
corresponding corrected program also fails in the pinned environment and
therefore does not establish a valid repaired state. We exclude IDs 14, 15,
36, and 41 because both the buggy and corrected programs pass, providing no
observable failing bug to repair. Thus, the retained set consists only of tasks
with a validated failing-to-passing buggy/corrected pair.

For every retained task, the buggy program fails the official test and the
corrected program passes that test. A generated repair is counted as successful
only if it passes the same official test. Most tasks use one deterministic test
execution. For the three tasks with statistical chi-square oracles (IDs 12, 26,
and 39), the candidate is evaluated five times and must pass at least four
executions.

The model receives the buggy program and a concise behavioral specification
derived from the publicly reported defect~\citep{bugs4q}. The corrected program
and official test remain hidden from the model. Thus, Bugs4Q success is defined
by the benchmark's task-specific behavioral oracle rather than by the
KL-divergence criterion used for the controlled mutation corpus.

Compatibility preprocessing is restricted to visualization-only behavior.
Plot generation is disabled for ID 2, and unrelated circuit-drawing or
visualization operations are removed from IDs 6, 8, 19, 24, 25, 31, 39,
and 42. These changes are applied symmetrically to the buggy and corrected
programs and do not alter the fault-relevant computation.

Validation uses Python 3.13, Qiskit 2.3.0, Qiskit Aer 0.17.2,
Qiskit Machine Learning 0.9.0, Qiskit Experiments 0.13.0, and
Qiskit IBM Runtime 0.45.0.

\subsection{Results}

\begin{center}
\begin{tabular}{lr}
\hline
Method & Passed \\
\hline
QBugLM & 17/29 \\
LDB & 18/29 \\
Self-Debugging & 12/29 \\
NL-Debugging & 7/29 \\
RING & 9/29 \\
\textbf{QuRepair (ours)} & \textbf{21/29} \\
\hline
\end{tabular}
\end{center}

QuRepair repaired 21 of the 29 external Bugs4Q tasks (72.4\%). LDB repaired
18 tasks (62.1\%). Thus, QuRepair achieved three additional successful repairs
over the strongest baseline on the external evaluation. The result indicates
that QuRepair remains effective on independently collected Qiskit defects
evaluated using task-specific official tests.

The external set includes defects whose semantic structure is not captured by
a single local mutation. For example, inverse-QFT failures in phase estimation
can involve missing swaps, incorrect ordering of Hadamard and controlled-phase
operations, and incorrect phase angles. Such cases are valuable because they
test whether QuRepair can reason about interacting quantum-program errors
rather than only isolated mutation patterns.

\section{Framework-Aware Linters}
\label{app:linters}

QuRepair performs deterministic, source-only static analysis
before LLM repair. The active linter receives only the candidate source code,
the framework identifier, and the selected ruleset; it does not receive the
clean program, mutation type, expected patch, or execution oracle. A diagnostic
is therefore repair evidence rather than a repair prescription.

The active linters were informed by the rule concepts and quantum-specific
diagnostic goals of LintQ \citep{LintQ}, an earlier static analyzer built on CodeQL \citep{codeql}, but were reimplemented for
the framework versions used in this evaluation. Rather than executing the
earlier CodeQL backends, the active method uses framework-aware source
extraction followed by a shared conservative semantic analyzer.

\subsection{Qiskit}

For Qiskit, the extractor recognizes supported circuit method invocations,
selected \texttt{append} calls, and in-place circuit composition, and converts
them into an ordered representation of operations and qubit use. The shared
analyzer reports structural evidence such as repeated or cancelling operations,
repeated measurement, operations following measurement, anomalous parameter or
control--target patterns, and missing or extra corresponding operations.

Qiskit additionally performs definite source-level checks for insufficient or
out-of-range classical measurement targets and recognized classical conditions
that read a classical register before a definite measurement write. These checks
are intentionally conservative: the linter does not attempt to validate every
Qiskit API call, infer arbitrary dynamic Python behavior, or prove that an
unrecognized operation is safe.

\subsection{Cirq}

The Cirq backend uses the same source-only architecture, with Cirq-specific
extraction for supported gate constructions and operations inserted into
circuits, including selected \texttt{Circuit} construction, append, composition,
and controlled-operation patterns. The resulting operation sequence is analyzed
using the shared structural rules.

The active implementation does not claim a complete model of all Cirq concepts,
including arbitrary \texttt{Qid} identities, moments, measurement keys,
\texttt{FrozenCircuit}s, nested \texttt{CircuitOperation}s, or all
classically-controlled operations. Consequently, unsupported or highly dynamic
constructs may produce no linter evidence; absence of a diagnostic is not a
proof of correctness.

\subsection{PennyLane}

For PennyLane, the linter statically recognizes supported \texttt{qml} operation
calls, wire arguments, and selected controlled-operation wrappers. It then
reports the same conservative structural evidence used for the other Python
frameworks, including repeated or cancelling operations, repeated measurement,
operations following measurement, and anomalous operation patterns.

The analysis does not attempt to fully reconstruct QNodes, tapes, terminal
return semantics, or arbitrary dynamic Python behavior. Unsupported constructs
may therefore yield no diagnostic; an empty diagnostic set is not evidence that
the program is correct.

\subsection{OpenQASM}

OpenQASM analysis combines the shared source-level semantic analysis with the
native \texttt{LintOpenQASM} parser and AST analyzer. The default native ruleset
reports parse and version failures, include failures, duplicate declarations,
undefined symbols, invalid indices, invalid gate arity, duplicate qubit
operands, uninitialized classical reads, and repeated measurement.

An expanded ruleset additionally reports operations after measurement,
constant classical bits caused by reset--measurement patterns, and discarded
measurement results. OpenQASM source does not contain Python framework calls,
so framework-API checks are intentionally outside the scope of this backend.

\subsection{Diagnostic Normalization}

All backends return a shared report containing the framework, analysis status,
diagnostic count, runtime, and normalized diagnostics. Each diagnostic includes
a rule identifier, severity, concise message and explanation, source location
and region when available, affected operation and qubits when available, and
structured evidence.

The repair prompt receives a bounded representation of this normalized report.
If analysis produces no findings, the method records an empty diagnostic set
rather than inventing an explanation. Parse failures are preserved as explicit
diagnostics, while linter infrastructure failures halt the attempt instead of
being silently interpreted as an empty result.

\section{Evaluation Details}
\label{app:evaluator}

The evaluator is shared by all debugging methods and is the sole authority for
final repair success. Model-facing method stages provide repair assistance but
do not determine semantic correctness.

\subsection{Evaluation Procedure and Settings}

For each candidate, the evaluator parses or imports the generated source,
verifies the task-specific execution interface, and constructs the quantum
computation. Python tasks must expose the required entrypoint and produce the
required circuit or QNode type; OpenQASM tasks must be valid complete programs.
Syntax or construction failures, missing entrypoints, invalid return types,
zero-qubit outputs, missing required measurement output, timeouts, and
simulator errors cause evaluation failure.

The evaluator supports Qiskit, Cirq, PennyLane, and OpenQASM~3 through
framework-specific execution adapters. Qiskit circuits are executed with
Qiskit Aer, Cirq circuits with \texttt{cirq.Simulator}, PennyLane tasks through
their returned QNodes, and OpenQASM~3 programs through Qiskit's OpenQASM
importer and Qiskit Aer. For QAOA tasks, whose circuits are intentionally
unmeasured, the evaluator instruments a copy of the circuit to measure all
qubits. Execution success alone does not imply semantic success.

The primary controlled experiments use 16,384 shots and seed 12,345 for every
candidate. The same settings are supplied to all debugging methods within a
comparison. The experiment environment uses Qiskit 2.3.0, Qiskit Aer 0.17.2,
Cirq 1.7.0, PennyLane 0.45.1, and \texttt{openqasm3} 1.0.1. Provider-side
model randomness is controlled by the method-specific generation settings
described in Appendix~\ref{app:models}.

\subsection{Semantic Comparison and Reference Isolation}

Framework-native outputs are converted to canonical binary-string count
distributions. Framework-specific output conventions are handled by the
adapters, and counts are converted to relative frequencies without additive
pseudo-count smoothing. The evaluator rejects outputs whose bit width differs
from that of the reference.

Let \(p\) be the normalized reference distribution and \(q\) the normalized
candidate distribution over the resulting output strings. The primary
discrepancy measure is

\[
D_{\mathrm{KL}}(p \mathbin\Vert q)
=
\sum_x p(x)\log\frac{p(x)}{q(x)}.
\]

After normalization, zero probabilities used in the numerical computation are
clipped with \(\epsilon=10^{-12}\): terms are evaluated using
\(\max(p(x),\epsilon)\) and \(\max(q(x),\epsilon)\). A candidate is
semantically successful only if execution succeeds, its output width matches
the reference, and

\[
D_{\mathrm{KL}}(P_{\mathrm{reference}}
\mathbin\Vert P_{\mathrm{candidate}}) < 0.05.
\]

The inequality is strict; a value equal to \(0.05\) is a failure.

Reference behavior is precomputed for each prepared task, so every method is
judged against the same target. The clean reference program, exact reference
and candidate distributions, and numerical KL-divergence value are not
provided to the debugging model. A method may receive only sanitized derived
feedback, such as a pass/fail verdict or coarse failure class.

\section{Model Configuration}
\label{app:models}

All provider calls are routed through a shared model interface that records
the model identifier, decoding parameters, token usage, and generation metadata.

The controlled method comparison uses GPT-4o as the underlying LLM for
Self-Debugging, LDB, RING, NL-Debugging, QBugLM, and QuRepair. Holding the model fixed ensures that the primary
comparison isolates differences in debugging procedures and available
evidence rather than differences in base-model capability. QuRepair additionally issues typed Jev Decisions API calls for its diagnosis (Appendix~\ref{app:quantum_aware}), and all code is generated by the repair LLM.

For RQ3, QuRepair is additionally evaluated using Qwen3-8B~\citep{qwen3}, Claude Sonnet~4~\citep{claude4}, and Gemini~3.8
Flash~\citep{gemini38} to study robustness across different model families. 
For QuRepair, the repair model is varied across experiments, while Jev remains
  fixed across all model configurations. Specifically, every repair model uses
  the same Jev model (\texttt{typesafe/jev-1.13}) and the same Jev endpoint and
  configuration. Direct repair does not use Jev.
  
\paragraph{Gemini-specific settings.}
For Gemini~3.8 Flash, QuRepair uses a completion cap of 65,536 tokens because
reasoning tokens count towards the limit. The model returns plain source code
instead of calling the repair submission tool, circuit renderings above 2,000
characters are omitted from the repair prompt, and empty responses are retried
up to four times. Direct repair with Gemini uses a cap of 16,384 tokens.

The direct-repair baseline uses a single model generation per task with
  temperature \(0.0\). The model receives the behavioral specification and the
  buggy program and is instructed to return one complete repaired program. The
  resulting candidate is then evaluated once using the private task oracle. This
  baseline is non-iterative: it receives no execution or evaluator feedback and
  performs no feedback-guided refinement. Retries caused by transient provider
  or network failures are request-level retries only and do not constitute
  additional repair attempts.

Most methods use deterministic decoding with temperature $0$. RING is the
exception and follows its multi-candidate generation protocol with temperature
$0.7$ and $\texttt{top\_p}=1.0$, generating ten candidates and evaluating the
three highest-ranked candidates. Apart from the Gemini-specific settings above, all remaining generation
parameters are fixed globally and recorded in the experiment metadata.
\section{Complete Experimental Results}
\label{app:results}

We report method-runtime measurements on the matched 152-task benchmark.
Each method was evaluated on 152 tasks in each of four frameworks, yielding
608 task--framework jobs per method. All methods used GPT-4o as the repair model; our pipeline additionally
invoked Jev through the Decisions API. Recorded token totals for our
pipeline include both services unless explicitly labeled repair-model-only.
\begin{table}[t]
\centering
\small
\setlength{\tabcolsep}{5pt}
\renewcommand{\arraystretch}{1.05}
\caption{Runtime efficiency on the matched 152-task benchmark.
Panel A reports mean pipeline time per job. Panel B reports amortized
pipeline time per successful repair, computed as total recorded pipeline
time divided by the number of successful repairs. All values are in seconds;
lower is better.}
\label{tab:runtime_results}

\begin{tabular}{lrrrrr}
\toprule
Method & Qiskit & Cirq & PennyLane & OpenQASM & Overall \\
\midrule

\multicolumn{6}{l}{\textbf{Panel A: Mean pipeline time per job}} \\
\addlinespace[2pt]
Self-Debugging & 24.9 & \textbf{38.6} & 36.8 & 49.2 & 37.4 \\
LDB            & 413.8 & 462.2 & 436.0 & 1,275.8 & 647.0 \\
RING           & 105.3 & 143.4 & 117.0 & 92.5 & 114.5 \\
NL-Debugging   & 113.0 & 160.5 & 231.2 & 95.5 & 150.0 \\
QBugLM         & 119.3 & 279.0 & 218.1 & 242.6 & 214.8 \\
\textbf{QuRepair (ours)}  & \textbf{17.8} & 60.7 & \textbf{28.5}
               & \textbf{36.5} & \textbf{35.9} \\

\midrule
\multicolumn{6}{l}{\textbf{Panel B: Amortized pipeline time per repair}} \\
\addlinespace[2pt]
Self-Debugging & 94.5 & 162.8 & 233.4 & 267.3 & 177.5 \\
LDB            & 776.6 & 1,133.1 & 1,616.5 & 6,687.0 & 1,846.8 \\
RING           & 136.8 & 294.6 & 291.6 & 540.6 & 250.5 \\
NL-Debugging   & 1,227.1 & 677.6 & 2,067.1 & 1,319.2 & 1,169.6 \\
QBugLM         & 187.0 & 706.8 & 460.5 & 647.0 & 456.6 \\
\textbf{QuRepair (ours)}  & \textbf{23.0} & \textbf{86.2} & \textbf{43.4}
               & \textbf{97.2} & \textbf{57.1} \\

\bottomrule
\end{tabular}
\end{table}

\paragraph{Analysis.}
QuRepair has the lowest overall mean reported pipeline time per job
(35.9\,s), narrowly below Self-Debugging (37.4\,s). It has the lowest
per-job mean for Qiskit, PennyLane, and OpenQASM, while Self-Debugging is
lower for Cirq (38.6\,s versus 60.7\,s).

QuRepair also has the lowest amortized reported pipeline time per
successful repair in every framework, with an overall value of 57.1\,s,
compared with 177.5\,s for Self-Debugging, the next-lowest method.

The amortized measure assigns the time spent on unsuccessful attempts to the
successful outcomes. It therefore represents aggregate recorded pipeline time
per successful repair rather than the duration of an individual successful
job. 

\begin{table}[htbp]
\centering
\scriptsize
\setlength{\tabcolsep}{3pt}
\caption{Recorded model usage and inference cost on the matched 152-task benchmark
(608 jobs per method). Token totals include input and output tokens from
all attempted jobs. Per-success values divide those totals by the credited
successes; RING uses credited Top@3 successes. Costs are in USD.}
\label{tab:token_accounting}
\begin{tabular}{lrrrrrr}
\toprule
Method & Successes & Calls & Total tokens &
Tokens/success & Calls/success & Cost (USD) \\
\midrule
Self-Debugging & 128 & 2,344  & 10,073,211 & 78,697  & 18.31 & 32.44 \\
LDB            & 213 & 2,747  & 8,365,438  & 39,274  & 12.90 & 28.77 \\
RING           & 278 & 608    & 1,510,405  & 5,433   & 2.19 & 8.06 \\
NL-Debugging   & 78  & 10,492 & 13,782,283 & 176,696 & 134.51 & 60.84 \\
QBugLM         & 286 & 12,267 & 71,363,522 & 249,523 & 42.89 & 139.00 \\
\textbf{QuRepair (ours)}
               & \textbf{382} & \textbf{3,745} &
                 \textbf{26,289,610} & \textbf{68,821} & \textbf{9.80} & \textbf{37.57} \\
\midrule
Four non-RING baselines pooled
               & 705 & 27,850 & 103,584,454 & 146,928 & 39.50 & 261.05 \\
\bottomrule
\end{tabular}
\end{table}

\paragraph{Model-token accounting.}
The pooled row combines Self-Debugging, LDB, NL-Debugging, and QBugLM:
$103{,}584{,}454/705=146{,}928$ tokens per credited repair. For QuRepair,
the repair model used 8,261,924 tokens in 1,650 recorded calls, while Jev
Decisions API calls used 18,027,686 tokens in 2,095 recorded calls. Thus,
including both services gives $26{,}289{,}610/382=68{,}821$ recorded
tokens per credited repair, or 53.2\% fewer than the pooled non-RING
baselines. Repair-model usage alone is
$8{,}261{,}924/382=21{,}628$ tokens per credited repair. These are
amortized quantities: tokens consumed by unsuccessful attempts remain in
the numerator.

\section{Paired Component-Ablation Details}
\label{app:ablation_details}

\begin{table}[h]
\centering
\small
\caption{Diagnosis-stage configurations against the 382/608 evaluation (608 jobs). Cost: total recorded inference expenditure; time: mean pipeline time per instance.}
\label{tab:diagnosis_controls}
\setlength{\tabcolsep}{5pt}
\begin{tabular}{lrrr}
\toprule
Configuration & Success (\%) & Cost (\$) & Time (s) \\
\midrule
\textbf{Full QuRepair (Jev)}
    & \textbf{62.83} & \textbf{37.57} & \textbf{35.88} \\
GPT-4o diagnosis
    & 58.88 & 83.94 & 110.9 \\
No diagnosis
    & 60.86 & 41.56 & 47.60 \\
\bottomrule
\end{tabular}
\end{table}

The fully enabled 382/608 ablation control
and the four component ablations share a recorded code commit
and the same 608 benchmark jobs.
Exact two-sided McNemar tests use discordant job outcomes;
95\% confidence intervals for the percentage-point
differences are paired Wald intervals. Because model responses were not replayed from a shared cache, these single-run contrasts also include run-to-run stochasticity.

\begin{table}[h]
\centering
\small
\caption{Paired evidence-channel comparisons against the 382/608 evaluation. Positive differences favor the control; McNemar $p$-values are two-sided; 95\% CIs are paired Wald intervals.}
\label{tab:paired_component_ablation}
\setlength{\tabcolsep}{4pt}
\begin{tabular}{lrrrr}
\toprule
Removed channel & Success & Full-only / ablated-only & $p$ & 95\% CI (pp) \\
\midrule
None (full control) & 382/608 & -- & -- & -- \\
Quantum-semantic layer & 337/608 & 74 / 29 & $<0.001$ & [4.18, 10.62] \\
API evidence & 378/608 & 38 / 34 & 0.724 & [-2.08, 3.39] \\
Circuit rendering & 374/608 & 37 / 29 & 0.389 & [-1.30, 3.93] \\
Linter & 377/608 & 42 / 37 & 0.653 & [-2.04, 3.69] \\
\bottomrule
\end{tabular}
\end{table}

\end{document}